\PassOptionsToPackage{table}{xcolor}
\documentclass[sigconf,nonacm]{acmart}
\usepackage{xspace}
\usepackage{multirow}
\usepackage{algorithm}
\usepackage{algorithmicx}
\usepackage{algpseudocode}
\usepackage[table]{xcolor}
\usepackage{subcaption,enumitem}
\usepackage{bbm}
\AtBeginDocument{%
  }

\setcopyright{none}
\renewcommand\footnotetextcopyrightpermission[1]{}

\author{Eunsu Baek}
\affiliation{\institution{}\city{}\country{}}
\author{Hongjun Suh}
\affiliation{\institution{}\city{}\country{}}
\author{Woojin Jang}
\affiliation{\institution{}\city{}\country{}}
\author{Dayeon Woo}
\affiliation{\institution{}\city{}\country{}}
\author{Jinmo Yang}
\affiliation{\institution{}\city{}\country{}}
\author{Reeahn Kim}
\affiliation{\institution{}\city{}\country{}}
\author{Taesik Gong}
\affiliation{\institution{}\city{}\country{}}
\author{Hyung-Sin Kim}
\affiliation{\institution{}\city{}\country{}}
\renewcommand{\shortauthors}{Baek et al.}
\hypersetup{pdfauthor={Eunsu Baek, Hongjun Suh, Woojin Jang, Dayeon Woo, Jinmo Yang, Reeahn Kim, Taesik Gong, Hyung-Sin Kim}}

\begin{document}

\newcommand{\benchmark}{\textit{ImageNet-ES Meta}\xspace}
\newcommand{\rbenchmark}{\textit{Real-ES Meta}\xspace}
\newcommand{\playground}{\textit{ES-Suite}\xspace}
\definecolor{esblue}{RGB}{200, 225, 245}
\definecolor{metared}{RGB}{248, 215, 215}
\definecolor{amppurple}{RGB}{225, 210, 240}

\title{ES-Suite: A Multi-Task Benchmark and Measurement Study of Environment-Sensor Shifts}

\begin{abstract}
Evaluating sensing choices across perception tasks requires alternative captures of the same scene, aligned annotations, and acquisition-cost measurements. We present \playground, a multi-task benchmark and measurement study of environment–sensor shifts.
\benchmark{} aligns annotations for detection, instance segmentation, referring expression comprehension and segmentation, and captioning with controlled recaptures. Task-specific human review and annotation audits support approximately 2.2 million annotation–capture associations.
\rbenchmark{} adds 15,950 captures of 36 physical scenes with acquisition records. Together, they enable matched comparisons across tasks and models. Across 66 models and six tasks on \benchmark, we characterize sensing headroom, near-optimal settings, selection signals, and shared-camera trade-offs.
Auto-exposure leaves substantial headroom, but prediction reliability need not imply capture-selection utility: under the evaluated protocols, confidence better distinguishes successful localization and grounding predictions, yet pixel entropy matches or exceeds its mean capture-selection performance. Sensing choices transfer imperfectly across models, and single-task selectors leave gaps to a ground-truth-assisted joint-task reference. Physical-scene experiments reproduce task/model-dependent preferences under the tested conditions, while live Jetson–camera measurements quantify acquisition, inference, and energy costs under bounded capture budgets.
\end{abstract}


\begin{teaserfigure}
  \includegraphics[width=\textwidth]{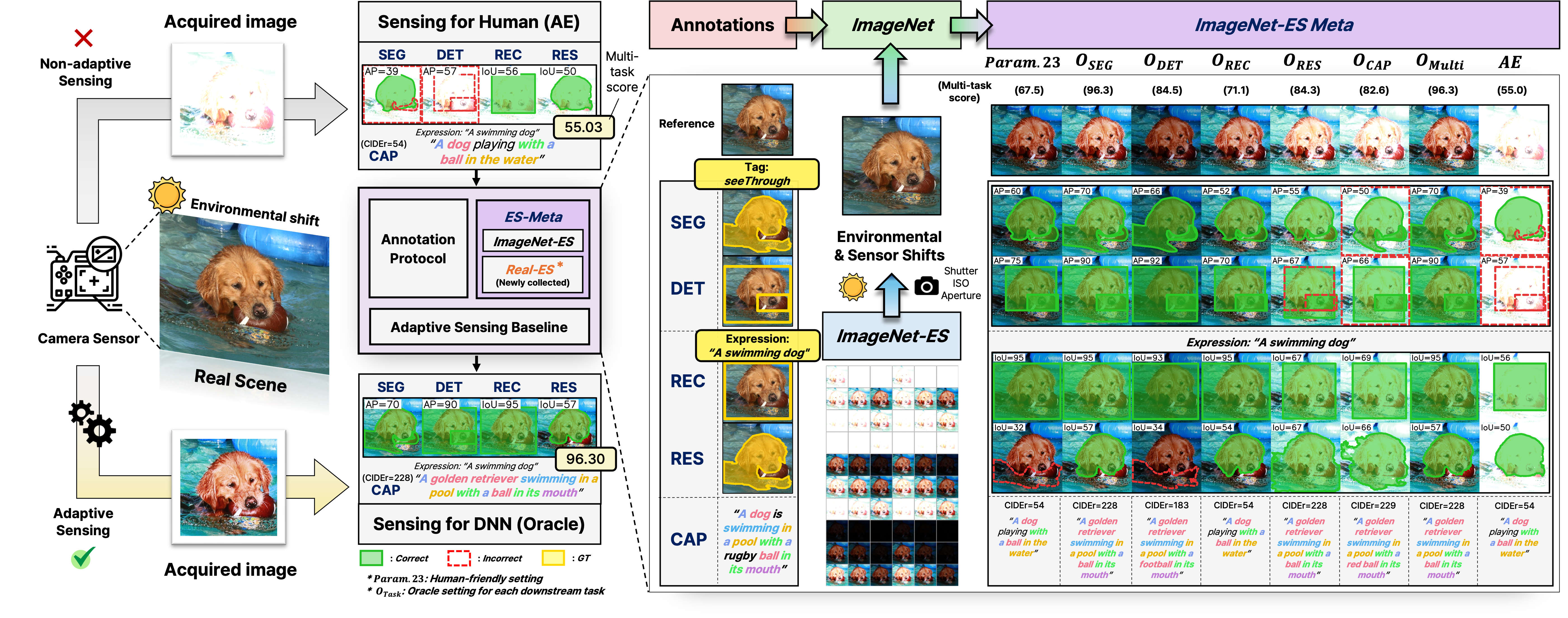}
  \vspace{-6ex}
  \caption{\playground{} overview. \benchmark{} aligns spatial and language annotations with controlled recaptures; \rbenchmark{} adds physical scenes and acquisition records (Fig.~\ref{fig:dataset_stats}). The illustrated Luminous scene contrasts auto-exposure (AE) with ground-truth-assisted capture selection and shows that task-specific optima can differ. These oracle choices motivate measurements of sensing utility and shared-camera trade-offs; they are diagnostic references, not deployable policies. Green: correct; red dashed: incorrect; yellow: ground truth; colored caption words indicate reference–prediction matches.
  }
  \label{fig:teaser}
\end{teaserfigure}

\maketitle

\section{Introduction}

A camera serving several perception tasks makes a shared decision before any model runs: \textit{how to acquire the image}. Exposure, gain, and aperture interact with illumination and scene conditions to determine the observations available to detection, segmentation, language grounding, and captioning. These \textbf{environment–sensor (ES) interactions} can change downstream performance even when model weights remain fixed~\cite{baek2024unexplored,baekadaptive,choi2026emerging}. A capture useful for one task may be less useful for another, while acquiring separate task-specific images incurs additional cost. Understanding sensing therefore requires measuring not only whether a model succeeds on an image, but also \textbf{how alternative sensing choices affect different tasks and what those choices cost}.

Active perception and task-driven exposure control already recognize acquisition as a decision variable~\cite{bajcsy1988active,onzon2021neural}. Systematic comparison across tasks, however, requires compatible task annotations on alternative captures of the same scene.
Fixed-image benchmarks such as COCO~\cite{lin2014microsoft} provide rich annotations but not repeated physical captures under specified camera settings. ImageNet-ES~\cite{baek2024unexplored} and ImageNet-ES Diverse~\cite{baekadaptive} provide controlled ES capture grids, but their classification labels cannot reveal how a sensing choice affects object boundaries, referred regions, or scene descriptions.
Evaluating tasks on unrelated datasets further confounds sensing effects with differences in scene content. Acquisition records are also needed to distinguish useful alternative observations from those that can be obtained within a practical budget.

We introduce \playground, a multi-task benchmark and measurement study of ES shifts. Its annotated resource, ES-Meta, comprises two complementary collections. \benchmark{} enriches existing controlled recapture grids with human-verified annotations for object detection, instance segmentation, referring expression comprehension and segmentation, and image captioning. Reusing reference annotations across corresponding captures yields  \textbf{$\sim$2.2 million annotation–capture associations}. With the source classification labels, the collection supports six-task evaluation and matched comparisons on overlapping annotated scenes.
\rbenchmark{} adds \textbf{15,950 captures of 36 physical scenes}, annotated using the same task definitions and linked to acquisition records.
Scenario-aware metadata, documented validation procedures, and evaluation tools support consistent and reproducible use.

The central capability is evaluating the consequences of the same sensing choice against multiple task objectives. Researchers can measure whether a capture selected for one model transfers to another, how much performance is sacrificed when tasks share a capture, and whether a common near-optimal setting exists despite different oracle preferences. Rich annotations thus do more than increase task coverage: they make \textbf{cross-task sensing trade-offs} measurable on matched observations.
The physical collection adds multi-object compositions and directly observed surface–illumination interactions, while acquisition records expose the cost of obtaining alternative captures.

We use this resource to study 66 models across six tasks on \benchmark, keeping model weights fixed. Auto-exposure, fixed-setting references, and ground-truth-assisted oracle selection quantify sensing headroom, while near-optimal configurations characterize sensitivity to the choice of setting. Simple confidence- and image-statistic-based selectors serve as diagnostic instruments.
The results reveal a distinction between prediction reliability and capture-selection utility: confidence better separates successful from unsuccessful predictions on localization and grounding, yet pixel entropy matches or exceeds its average capture-selection performance under the evaluated protocols. Captures selected for one model also transfer imperfectly to others, and single-task selection leaves performance gaps to a joint-task reference in the evaluated shared-camera workloads. These findings identify limitations that classification-only evaluation cannot characterize.

Controlled recaptures support repeatable photometric comparisons but
do not reproduce the depicted scenes' geometry and material interactions.
We therefore evaluate representative models on directly captured
physical scenes and use a live Jetson--camera implementation to measure
acquisition, inference, and energy costs. These complementary
measurements assess which sensing preferences persist and what they
cost to exploit under the tested conditions.
Live experiments on five physical scenes reveal a model-dependent
cost of candidate exploration. At $K=27$, Lens incurs $1.4\times$
the latency and $1.5\times$ the energy of AE with YOLO11m, but
$7.7\times$ and $10.8\times$, respectively, with MaskDINO, while
peak RAM remains comparatively similar within each model.
Acquisition dominates for YOLO11m, whereas repeated model evaluation
dominates for MaskDINO. AE also incurs acquisition costs as it adjusts
settings across successive frames.

Our contributions are threefold:
\begin{itemize}[leftmargin=*]
    \item \textbf{A shared-scene multi-task sensing benchmark.}
    ES-Meta combines aligned spatial and language annotations over controlled recaptures with physical scenes and acquisition records. Task-specific human review, cross-task consistency checks, and quantitative audits support reproducible comparisons across tasks and models.

    \item \textbf{A systematic characterization of sensing utility and trade-offs.} Across 66 models and six tasks on \benchmark, we characterize sensing headroom, near-optimal alternatives, selection-signal reliability, and model transfer. The study exposes a reliability–selection mismatch and measurable penalties from applying single-task sensing choices to joint workloads.

    \item \textbf{Physical-scene validation and live acquisition measurements.} Representative task evaluations and a Jetson–camera implementation examine which controlled-benchmark findings persist and quantify acquisition, inference, and energy costs under bounded budgets.
\end{itemize}

\begin{table*}[t]
\centering
    \captionsetup{font=small}
    \caption{\benchmark\ dataset statistics. The source ES benchmarks provide captures labeled only for classification, where each of the \textbf{2{,}000} reference scenes is expanded across environments and sensor configurations (auto-exposure $+$ manual control).
    \colorbox{metared}{Red} marks our reference annotations for richer perception tasks and \colorbox{esblue}{blue} the source ES captures;
    their product---the ES-expanded annotations (\colorbox{metared}{red}\,$\times$\,\colorbox{esblue}{blue}\,$=$\,\colorbox{amppurple}{purple})---shows how compact annotation effort is amplified across ES variations.
    Caption totals include all collected references; evaluation uses the accepted subset described in Section \ref{sec:bench_annotation}. Task-group image counts overlap and are not additive.
    }
    \label{tab:stats}
    \vspace{-2.5ex}
    {\footnotesize
    \setlength{\tabcolsep}{3pt}
    \renewcommand{\arraystretch}{1.0}
    \resizebox{\linewidth}{!}{%
    \begin{tabular}{ccl cc ccc c}
      \toprule
      \multirow{2}{*}{} & \multirow{2}{*}{Task} & \multirow{2}{*}{\shortstack[c]{Data Statistics}}
        & \multicolumn{2}{c}{Reference (Tiny-ImageNet~\cite{wu2017tinyimagenet})} & \multicolumn{2}{c}{Luminous~\cite{baek2024unexplored}} & Diverse~\cite{baekadaptive} & \multirow{2}{*}{Total} \\
      \cmidrule(lr){4-5}\cmidrule(lr){6-7}\cmidrule(lr){8-8}
        & & & Validation & Test & Validation & Test & Test & \\
      \midrule
      \multirow{4}{*}{\rotatebox[origin=c]{90}{\shortstack[c]{ES-Series\\ (Original)}}}
        & \multirow{4}{*}{\shortstack[c]{Image Classification}}
        & Num.\ Images        & 1{,}000 & 1{,}000 & \cellcolor{esblue}138{,}000 & \cellcolor{esblue}64{,}000 & \cellcolor{esblue}192{,}000 & \cellcolor{esblue}394{,}000 \\
        & & Num.\ Environments  & -- & -- & \cellcolor{esblue}2 & \cellcolor{esblue}2 & \cellcolor{esblue}6 & \cellcolor{esblue}-- \\
        & & AE$^*$ Shots / Env      & -- & -- & \cellcolor{esblue}5 & \cellcolor{esblue}5 & \cellcolor{esblue}5 & \cellcolor{esblue}-- \\
        & & Manual Shots / Env  & -- & -- & \cellcolor{esblue}64 & \cellcolor{esblue}27 & \cellcolor{esblue}27 & \cellcolor{esblue}-- \\
      \midrule
      \multirow{11}{*}{\rotatebox[origin=c]{90}{\shortstack[c]{\benchmark\\ (Richer Perception Tasks)}}}
        & \multirow{3}{*}{\shortstack[c]{Instance Segmentation\\\& Object Detection}}
        & \cellcolor{metared}Num.\ Images$^\dagger$       & \cellcolor{metared}115\,(212) & \cellcolor{metared}281\,(503)   & \cellcolor{amppurple}15{,}870  & \cellcolor{amppurple}17{,}984  & \cellcolor{amppurple}53{,}952  & \cellcolor{amppurple}88{,}202 \\
        & & \cellcolor{metared}Num.\ Masks/BBoxes & \cellcolor{metared}1{,}031 & \cellcolor{metared}2{,}116 & \cellcolor{amppurple}142{,}278 & \cellcolor{amppurple}135{,}424 & \cellcolor{amppurple}406{,}272 & \cellcolor{amppurple}687{,}121 \\
        & & \cellcolor{metared}Num.\ Meta Tags   & \cellcolor{metared}237   & \cellcolor{metared}366   & \cellcolor{amppurple}32{,}706  & \cellcolor{amppurple}23{,}424  & \cellcolor{amppurple}70{,}272  & \cellcolor{amppurple}127{,}005 \\
      \cmidrule(lr){2-9}
        & \multirow{4}{*}{\shortstack[c]{Referring Expression\\Comprehension \& Segmentation}}
        & \cellcolor{metared}Num.\ Images$^\dagger$      & \cellcolor{metared}87\,(212)  & \cellcolor{metared}235\,(503)   & \cellcolor{amppurple}12{,}006  & \cellcolor{amppurple}15{,}040  & \cellcolor{amppurple}45{,}120  & \cellcolor{amppurple}72{,}488 \\
        & & \cellcolor{metared}Num.\ Objects     & \cellcolor{metared}222 & \cellcolor{metared}591   & \cellcolor{amppurple}30{,}636  & \cellcolor{amppurple}37{,}824  & \cellcolor{amppurple}113{,}472 & \cellcolor{amppurple}182{,}745 \\
        & & \cellcolor{metared}Num.\ Expressions & \cellcolor{metared}820 & \cellcolor{metared}2{,}176 & \cellcolor{amppurple}113{,}160 & \cellcolor{amppurple}139{,}264 & \cellcolor{amppurple}417{,}792 & \cellcolor{amppurple}673{,}212 \\
        & & \cellcolor{metared}Num.\ Meta Tags   & \cellcolor{metared}7   & \cellcolor{metared}44    & \cellcolor{amppurple}966     & \cellcolor{amppurple}2{,}816   & \cellcolor{amppurple}8{,}448   & \cellcolor{amppurple}12{,}281 \\
      \cmidrule(lr){2-9}
        & \multirow{4}{*}{Image Captioning}
        & \cellcolor{metared}Num.\ Images      & \cellcolor{metared}200          & \cellcolor{metared}430          & \cellcolor{amppurple}27{,}600    & \cellcolor{amppurple}27{,}520    & \cellcolor{amppurple}82{,}560    & \cellcolor{amppurple}138{,}310 \\
        & & \cellcolor{metared}Num.\ Captions    & \cellcolor{metared}1{,}213      & \cellcolor{metared}2{,}603      & \cellcolor{amppurple}167{,}394   & \cellcolor{amppurple}166{,}592   & \cellcolor{amppurple}499{,}776   & \cellcolor{amppurple}837{,}578 \\
        & & \cellcolor{metared}Sentence Length   & \cellcolor{metared}14.52 ± 5.10 & \cellcolor{metared}15.37 ± 5.41 & \cellcolor{amppurple}-- & \cellcolor{amppurple}-- & \cellcolor{amppurple}-- & \cellcolor{amppurple}-- \\
        & & \cellcolor{metared}\shortstack[l]{Num.\ Ratings\\{\tiny (human : GPT)}}
          & \cellcolor{metared}\shortstack{8{,}824\\{\tiny (6{,}065 : 2{,}759)}}
          & \cellcolor{metared}\shortstack{18{,}699\\{\tiny (13{,}015 : 5{,}684)}}
          & \cellcolor{amppurple}\shortstack{1{,}217{,}712\\{\tiny (836{,}970 : 380{,}742)}}
          & \cellcolor{amppurple}\shortstack{1{,}196{,}736\\{\tiny (832{,}960 : 363{,}776)}}
          & \cellcolor{amppurple}\shortstack{3{,}590{,}208\\{\tiny (2{,}498{,}880 : 1{,}091{,}328)}}
          & \cellcolor{amppurple}\shortstack{6{,}032{,}179\\{\tiny (4{,}187{,}890 : 1{,}844{,}289)}} \\
      \bottomrule
    \end{tabular}%
    }}
    \\[2pt]
    {\scriptsize $^\dagger$\,\textit{Valid samples after label filtering, with initially sampled references in parentheses.}\quad $^*$\,\textit{AE: auto-exposure.}}
\vspace{-1.5ex}
\end{table*}

\section{Related Work and Benchmark Scope}

\textbf{Robustness and task-driven sensing.}
Data augmentation~\cite{hendrycksaugmix}, domain adaptation~\cite{ganin2016domain}, and image restoration~\cite{chen2018learning} improve robustness through model training or post-capture processing. Sensor control intervenes during acquisition and complements these approaches. Active perception~\cite{bajcsy1988active} and task-driven exposure control~\cite{onzon2021neural} already treat acquisition as a decision variable, while Lens~\cite{baekadaptive} and ATI~\cite{choi2026emerging} study test-time camera selection for frozen classification models.
\playground{}  provides infrastructure for comparing sensing choices across tasks, rather than proposing another controller or replacing model-side robustness.

\vspace{1ex}\noindent\textbf{Benchmark coverage.}
COCO~\cite{lin2014microsoft} and referring-expression benchmarks~\cite{yu2016modeling} provide rich annotations for fixed images, whereas ImageNet-ES~\cite{baek2024unexplored} and ImageNet-ES Diverse~\cite{baekadaptive} provide controlled recaptures with classification labels.
ES-Meta aligns spatial and language annotations with alternative captures, enabling cross-task comparisons without changing scene content. Its recapture core, \benchmark, supports repeatable photometric evaluation, and \rbenchmark{}  complements it with directly captured physical scenes and acquisition records.
Together, the collections support matched task evaluation and acquisition-cost analysis, rather than treating image utility as independent of how the image was obtained.

\vspace{1ex}\noindent\textbf{Selection signals and scope.}
Calibration and selective prediction~\cite{geifman2017selective,guo2017calibration} examine confidence and predictive risk on given inputs. Following Lens~\cite{baekadaptive}, capture selection ranks alternative observations of the same scene acquired under different sensor settings.
In this work, we distinguish these objectives and use \textit{confidence} and \textit{image statistics} as diagnostic probes, not proposed uncertainty estimators.
Our measurements characterize frozen perception models, specified sensing grids, and shared-camera workloads. Physical-scene and live-camera experiments assess transfer and operating costs on the tested platform, without assuming controlled recaptures represent all physical environments.

\section{ES-Meta: Complementary Multi-Task Capture Collections}
\label{sec:benchmark}

ES-Meta links task annotations to alternative observations of the same scene. \benchmark{}  provides controlled recaptures with aligned spatial and language labels. \rbenchmark{} complements them with physical scenes and acquisition records. Both use compatible task definitions, enabling matched comparisons while retaining their different acquisition conditions and coverage.

\subsection{Shared-Scene Annotations and Controlled Captures}

\textbf{Task alignment.}
We adopt COCO-family annotation formats~\cite{lin2014microsoft}. Instance masks and class labels support segmentation (SEG), with bounding boxes derived for detection (DET). Referring expressions link to the same instances through masks for referring expression segmentation (RES) and boxes for comprehension (REC). Multiple human-written captions support image captioning (CAP). \benchmark{} additionally retains the source classification labels. This alignment allows different task objectives to be evaluated on identical observations.

\begin{figure*}[t]
    \centering
    \begin{subfigure}[t]{\textwidth}
        \centering
        \includegraphics[width=\linewidth]{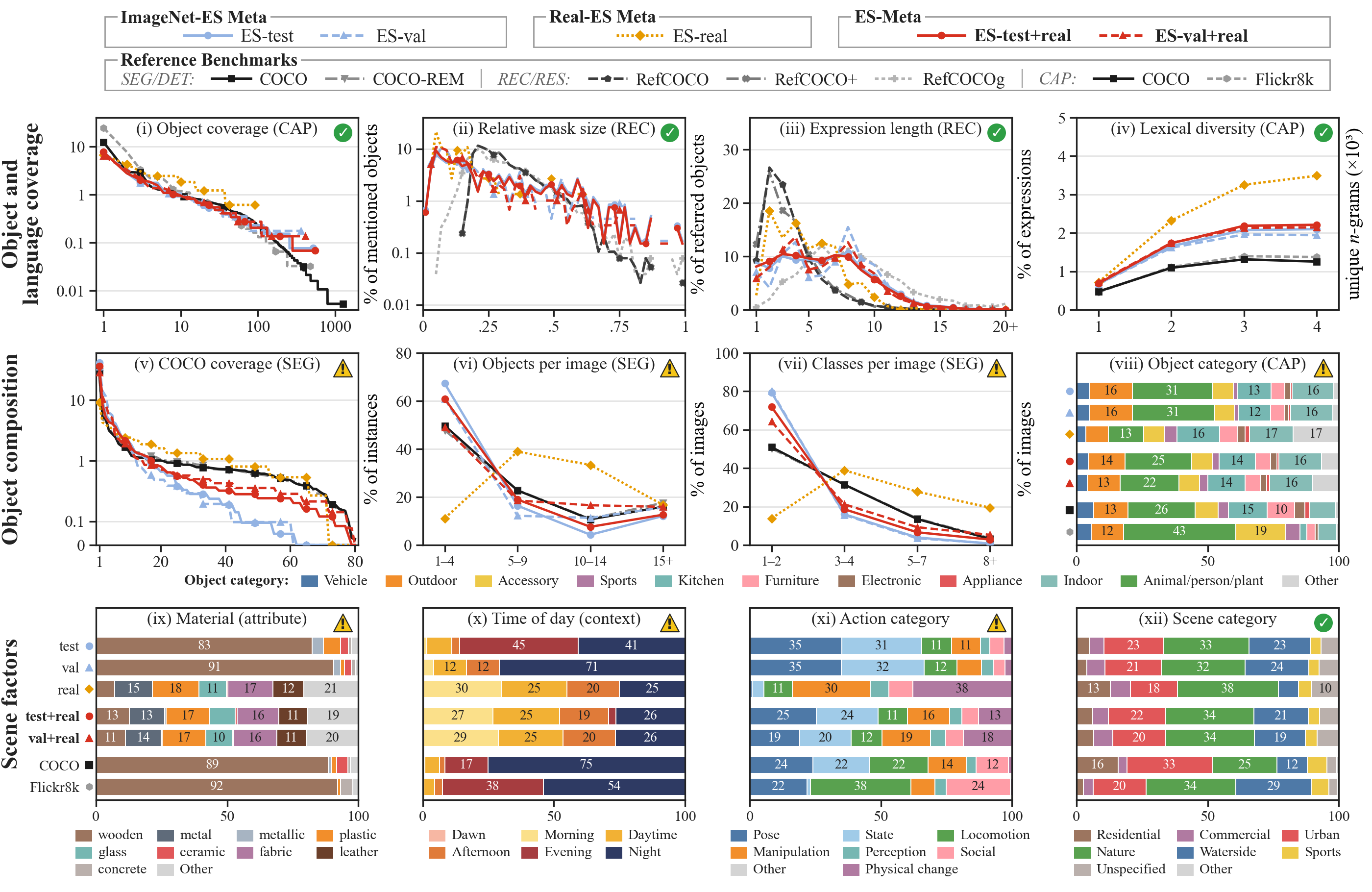}
    \vspace{-5ex}
        \caption{Scene and annotation coverage across representative tasks.
        CAP object distributions are estimated from model-generated image
        descriptions. See Appendix~B.2 for metric definitions
        and additional comparisons.}
        \label{fig:dataset_stats_panels}
    \end{subfigure}
    \par\vspace{4pt}
    \begin{subfigure}[t]{\textwidth}
        \centering
        \includegraphics[width=\linewidth]{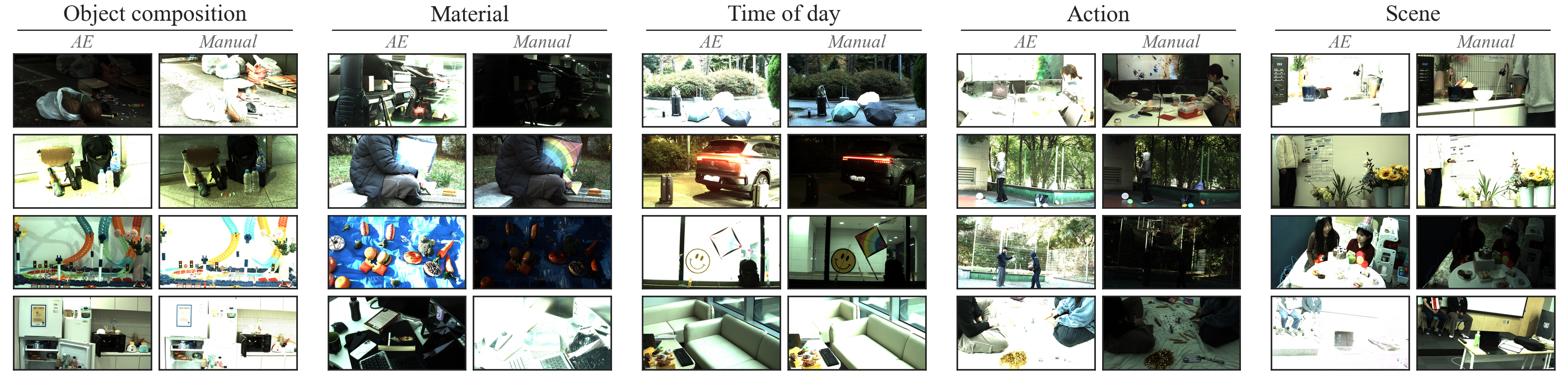}
    \vspace{-4ex}
        \caption{Representative Real-ES scenes. The column groups illustrate
        curation priorities identified in our coverage analysis.}
        \label{fig:real_es_qualitative}
        \label{fig:real-es-qualitative}
    \end{subfigure}
    \vspace{-2.5ex}
    \caption{\rbenchmark{} dataset statistics and capture examples. ES-val and
    ES-test are the two \benchmark{} splits and use 64- and 27-setting
    grids, respectively. \rbenchmark{} uses both sizes. The ES-Meta series combine each original split with \rbenchmark, counting each reference scene once. Black and gray series show task-specific benchmarks. The qualitative
    pairs hold scene and lighting fixed.
    The pooled series are descriptive coverage summaries, not evaluation partitions. Description-derived statistics reflect model-mentioned content; Real-ES material information comes from the scene inventory.
    }
    \label{fig:dataset_stats}
    \vspace{-2ex}
\end{figure*}

\vspace{1ex}\noindent\textbf{Capture grids and overlap.}
\benchmark{} draws from ImageNet-ES~\cite{baek2024unexplored} and ImageNet-ES Diverse~\cite{baekadaptive}. Luminous and Diverse contain two and six lighting conditions, respectively. Their test subsets recapture the same test-scene pool, separate from validation. Manual grids contain 64 settings per environment for validation and 27 for testing, alongside AE captures. The added annotations cover 671 reference scenes, of which 296 support all five added tasks: 87 validation and 209 test scenes (Table~\ref{tab:overlap}). Annotation availability varies by task because localization and grounding require eligible target objects. The overlap enables matched cross-task evaluation without implying that every scene supports every task.

Table~\ref{tab:stats} separates reference annotations from their reuse across captures. The 9,959 collected annotations yield $\sim$2.2 million annotation–capture associations, describing repeated evaluation under sensing variations rather than independent scene diversity. Collected annotations and accepted evaluation references are distinguished; rejected captions are retained with quality flags but excluded from evaluation (§\ref{sec:bench_annotation}).

\begin{table}[t]
    \centering
    \caption{Cross-task overlap of reference images.}
    \label{tab:overlap}
    \vspace{-3ex}
    {\footnotesize
    \renewcommand{\arraystretch}{1.15}

    \resizebox{.8\linewidth}{!}{%
    \begin{tabular}{cccc}
      \toprule
      \textbf{Combination} & \textbf{Validation} & \textbf{Test} & \textbf{Total} \\
      \midrule
      SEG $\cap$ RES & 87 & 235 & 322 \\
      SEG $\cap$ CAP & 104 & 251 & 355 \\
      RES $\cap$ CAP & 87 & 209 & 296 \\
      \midrule
      SEG $\cap$ RES $\cap$ CAP & 87 & 209 & 296 \\
      SEG $\cup$ RES $\cup$ CAP & 211 & 460 & 671 \\
      \bottomrule
    \end{tabular}%
    }
    }
    \medskip

    {\scriptsize\itshape
    RES $\subseteq$ SEG by construction; hence
    SEG $\cap$ RES $\cap$ CAP = RES $\cap$ CAP.
    }
    \vspace{-3ex}
\end{table}

\vspace{1ex}\noindent\textbf{Scenario-aware metadata.}
Instance tags distinguish depicted, reflected, imitation, crowd, and through-barrier objects. Referring expressions carry complexity, category-uniqueness, and target-size labels. Caption ratings record object accuracy, completeness, context, reliability, and linguistic quality. These fields expose annotation choices and enable difficulty-stratified evaluation;  Appendix~A.2 defines their semantics.

\begin{table}[t]
\centering
\begin{minipage}[t]{\dimexpr(\textwidth-\columnsep)/2\relax}
\vspace{0pt}
\centering
\caption{Real-ES collection and annotation scale. A condition is a
scene--lighting combination. Expanded labels reuse reference annotations.}
\vspace{-2ex}
\label{tab:real_es_scale}
\footnotesize
\setlength{\tabcolsep}{2pt}
\renewcommand{\arraystretch}{1.15}
\begin{tabular}{@{}p{\dimexpr.29\columnwidth-3pt\relax}p{\dimexpr.19\columnwidth-3pt\relax}p{\dimexpr.22\columnwidth-3pt\relax}p{\dimexpr.30\columnwidth-3pt\relax}@{}}
\toprule
\multicolumn{4}{@{}p{\columnwidth}@{}}{\textbf{(a) Physical collection}}\\
Environment & Scenes & Lighting / scene & Images\\
\midrule
Outdoor & 17 & 1 & 4,930\\
Indoor & 13 & 2 & 7,540\\
Darkroom & 6 & 2 & 3,480\\
\textbf{Total} & \textbf{36} & -- & \textbf{15,950}\\
\midrule
\multicolumn{3}{@{}p{\dimexpr.70\columnwidth-1pt\relax}}{Scene--lighting conditions} & 55\\
\multicolumn{3}{@{}p{\dimexpr.70\columnwidth-1pt\relax}}{Manual images (4 grids; 182/condition)} & 10,010\\
\multicolumn{3}{@{}p{\dimexpr.70\columnwidth-1pt\relax}}{AE frames ($4\times27$/condition)} & 5,940\\
\midrule
\multicolumn{4}{@{}p{\columnwidth}@{}}{\textbf{(b) Acquisition records}}\\
\multicolumn{3}{@{}p{\dimexpr.70\columnwidth-1pt\relax}}{AE activation sequences} & 220\\
\multicolumn{3}{@{}p{\dimexpr.70\columnwidth-1pt\relax}}{Valid manual transition latencies} & \texttt{9,982}\\
\multicolumn{3}{@{}p{\dimexpr.70\columnwidth-1pt\relax}}{Distinct source--target setting pairs} & \texttt{8,012}\\
\midrule
\multicolumn{4}{@{}p{\columnwidth}@{}}{\textbf{(c) Annotation and evaluation}}\\
Task & Reference & Expanded & Items / task\\
\midrule
DET / SEG & $M$ & $M_{\mathrm{ES}}$ & 15,950\\
REC / RES & $R$ & $R_{\mathrm{ES}}$ & $R_{\mathrm{ES}}$\\
CAP & $C$ & $C_{\mathrm{ES}}$ & 15,950\\
\bottomrule
\end{tabular}
\par\smallskip
\begin{minipage}{\columnwidth}
\footnotesize
Manual: $2\times3^3+2\times4^3=182$ images per condition.
AE: four activations with 27 consecutive frames each.
$M$, $R$, and $C$ count reference instances (mask + bbox), expressions,
and captions; ES denotes expansion across valid captures.
Items are images for DET/SEG/CAP and expression--image pairs for REC/RES.
Item counts assume all 36 scenes are valid for each task. Each reference
image is included in the capture count.
\end{minipage}
\end{minipage}
\vspace{-2.5ex}
\end{table}

\subsection{Physical Scenes and Acquisition Records}
\label{sec:bench_reales}

\textbf{Coverage-driven collection.}
The recapture core supports repeatable comparisons but retains the source photographs’ composition and observes reproduction surfaces rather than the depicted materials and geometry. Its instance annotations cover 66 COCO categories, and 208 of 396 annotated images contain a single category.
\rbenchmark{} therefore adds multi-object, multi-class compositions, occlusion, varied surface finishes, and object-use scenes. Direct capture also distinguishes depicted context from acquisition conditions: a photograph depicting dusk may still be recaptured in bright light. We sample outdoor scenes at different times and vary illumination at fixed indoor and darkroom viewpoints to examine its interaction with camera settings.

Figure~\ref{fig:dataset_stats} reports coverage and representative captures. The combined collections contain fewer one-to-two-class images than the corresponding recapture subsets.
Annotation-derived and description-based statistics are distinguished in Appendix~B.2; these comparisons characterize the curated collections rather than establish representativeness of all deployment environments.

\vspace{1ex}\noindent\textbf{Capture collection.}
\rbenchmark{} contains 36 scenes: 17 outdoor scenes captured at one time point each, 13 indoor scenes under high and low illumination, and 6 darkroom scenes under two illumination levels. These yield 55 scene–lighting conditions. Each condition includes four exposure–gain–iris grids containing 182 manual frames, plus four 27-frame sequences following AE activation. AE adjusts exposure and gain while holding the iris fixed. The resulting 15,950 images comprise 10,010 manual captures and 5,940 AE frames (Table~\ref{tab:real_es_scale}).
Appendix~E specifies parameter ranges, grid construction, AE initialization, frame-validity criteria, and timing/power instrumentation.

\vspace{1ex}\noindent\textbf{Acquisition records.}
A Jetson AGX Orin controls an Allied Vision GT2000C camera over Gigabit Ethernet, varying exposure, gain, and iris while keeping zoom and focus fixed. Each manual capture records its source and target settings and the interval from control request to RGB availability, separated into control, acquisition/transfer, and image preparation. A source–target lookup table supports cost accounting for measured transitions; Table 3 distinguishes valid measurements from distinct setting pairs. AE sequences retain activation and frame timestamps. During model experiments, the Jetson runs inference and selects candidate captures; camera-adapter input power and Jetson module power are measured separately. These records connect alternative observations to measured acquisition costs rather than exposure time alone.
Instrumentation details appear in Appendix~E.

\begin{figure}[t]
\centering
\IfFileExists{figs/real_es_testbed.pdf}{%
  \includegraphics[width=\linewidth,height=55mm,keepaspectratio]{figs/real_es_testbed.pdf}}{%
  \IfFileExists{figs/real_es_testbed.png}{%
    \includegraphics[width=\linewidth,height=55mm,keepaspectratio]{figs/real_es_testbed.png}}{%
    \IfFileExists{figs/real_es_testbed.jpg}{%
      \includegraphics[width=\linewidth,height=55mm,keepaspectratio]{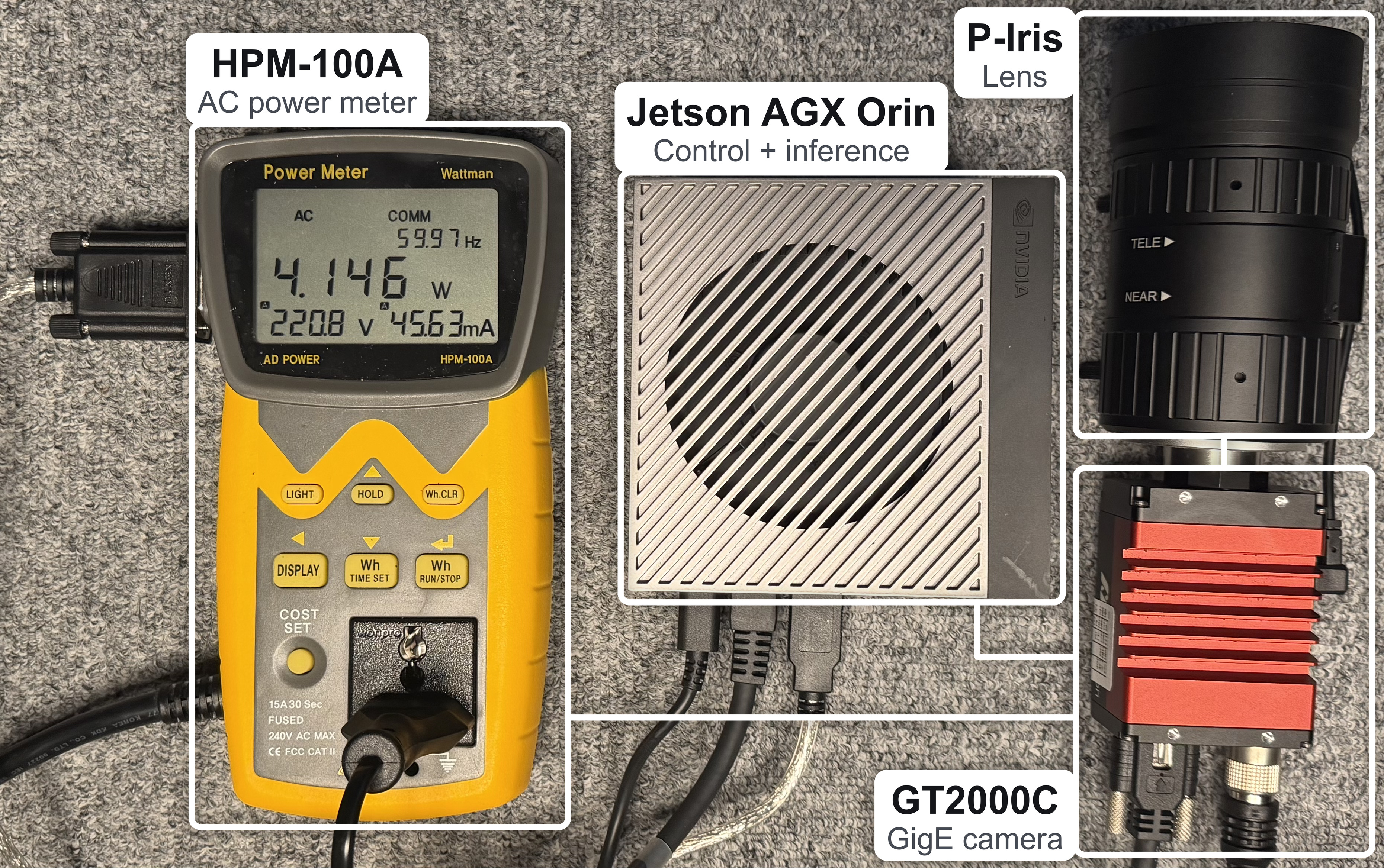}}{%
      \fbox{\parbox[c][18mm][c]{\dimexpr\linewidth-2\fboxsep-2\fboxrule\relax}{%
        \centering\textbf{Adaptive sensing testbed}\\[2pt]
        GT2000C / P-Iris $\longleftrightarrow$ Jetson AGX Orin\\
        GigE camera control and frame transfer\\
        HPM-100A at the camera adapter AC input}}}}}
\vspace{-3ex}
\caption{Adaptive sensing testbed. The Jetson controls the camera, receives its frames, and runs the perception models. The HPM-100A measures power at the camera adapter's AC input.}
\label{fig:real_es_testbed}
\vspace{-3ex}
\end{figure}

\begin{figure*}[t]
\centering
\resizebox{\linewidth}{!}{
    \includegraphics{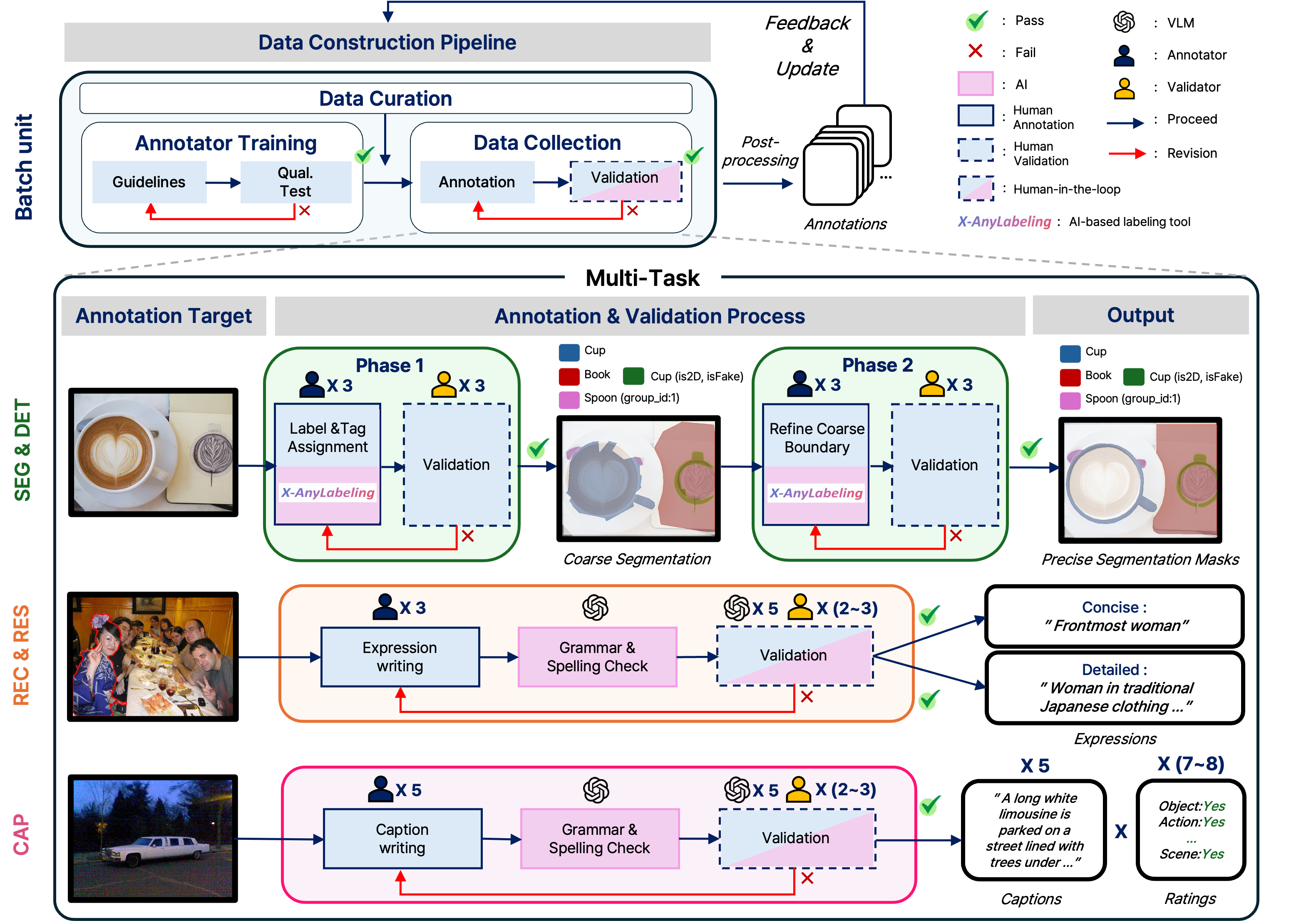}
}
\vspace{-5.5ex}
\caption{
Quality-controlled multi-task annotation. Qualified annotators follow task-specific procedures for instance labels, referring expressions, and captions. Review and revision precede consolidation; verified masks link spatial and grounding annotations. AI tools assist labeling and checking, while human review remains part of acceptance. Appendix~A provides the complete protocols.
}
 \vspace{-2ex}
\label{fig:pipeline}
\end{figure*}

\subsection{Annotation Construction and Quality Assurance}
\label{sec:bench_annotation}

\textbf{Quality-controlled construction.}
Each reference annotation is reused across ES captures, so a labeling error can affect multiple sensing comparisons. We therefore combine task-specific annotation criteria, reviewer-guided revision, and cross-task consistency checks (Figure~\ref{fig:pipeline}). Annotators receive task-specific training and must pass qualification tests before production; submitted labels undergo review rather than being accepted directly from automated tools.

For DET/SEG, three annotators independently label each image in two phases: object identification and coarse masks, followed by boundary refinement. Reviewers assess completeness, class correctness, instance identification, and boundary precision, returning failures for revision. Final masks and tags are fused by majority voting, and detection boxes are derived from the masks.
For REC/RES, expressions are written against verified target masks and checked for uniqueness, factualness, and clarity; invalid expressions are revised, while valid alternatives are retained.
For CAP, five or six annotators provide descriptions under explicit content and reliability criteria. Captions receive two human ratings and a GPT rating, with an additional human rating when disagreement exceeds the specified threshold. VLMs assist checking and validation rather than replacing human verification.
All 3,816 collected \benchmark{} captions have quality flags, while only the 3,582 passing the documented filter serve as evaluation references.

\vspace{1ex}\noindent\textbf{Reference reuse}.
Shared labels in \benchmark{} describe the reference ImageNet scene rather than independent annotations of each exposure. Their reuse is supported by stable task targets and corresponding image coordinates across captures; reference-label audits assess label quality, not this cross-capture correspondence.
For each \rbenchmark{} scene, one reference image is randomly selected from AE and manual captures with stable brightness distributions and annotated using the shared protocol. Labels are associated only with captures for which they remain applicable. Reference-label quality and applicability across captures are separate requirements: the audits below assess the former and do not establish validity for every acquisition condition.

\vspace{1ex}\noindent\textbf{Quality evidence.}
Under the stated review criteria, an audit of 100 \benchmark{} images found no DET/SEG violation in 80.0\% of 300 reviewer assessments. A separate blind audit flagged 4 of 100 grounding pairs. A three-rater audit of 100 captions yielded a mean rubric score of 4.54/5. These results characterize the audited samples under the specified criteria.
Appendix~B.3 provides detailed errors, agreement statistics, and the human–VLM substitution analysis.

\vspace{1ex}\noindent\textbf{Evaluation units.}
DET, SEG, and CAP use one evaluation item per image; REC and RES use one per expression–image pair. Multiple caption references therefore do not multiply captioning queries.
Tables~\ref{tab:stats}-\ref{tab:real_es_scale} distinguish reference labels, expanded associations, capture counts, and task overlap.

\section{Measurement Protocol and Reference Selectors}
\label{sec:preliminary}

We measure downstream task utility, selection-signal reliability, and acquisition cost using matched captures. Models remain frozen, so comparisons vary sensing choices rather than model parameters. Task-agnostic controls, ground-truth-assisted references, and simple label-free selectors provide common operating points for the study.

\subsection{Matched-Capture Evaluation}

Let \(x_{s,e,p}\) denote scene \(s\) captured under environment \(e\) with configuration \(p\in P\). Following the capture-and-select setup of Lens~\cite{baekadaptive}, a candidate-selection algorithm chooses \(P'\subseteq P\), with \(|P'|=K\). After acquiring these candidates, a label-free score \(Q\) selects
\begin{equation}
\hat p=\arg\max_{p\in P'}Q(x_{s,e,p};M).
\label{eq:criteria}
\end{equation}
For \benchmark, \(P\) contains the 27 manual test configurations; AE is evaluated separately. The target model $M$ and, for grounding, the referring expression remain fixed across candidates. We suppress the expression in \(Q\) for readability. Unless stated otherwise, the controlled study uses \(P'=P\); restricted-budget and Real-ES experiments specify their candidate sets separately.
Restricted-budget experiments use uniform, grid-based, or cost-prioritized candidate selection (Appendix~D.2). This protocol evaluates selection among acquired observations, not direct prediction of the next camera setting.

\subsection{Controls, References, and Selection Signals}

\textbf{Task-agnostic controls.}
\textbf{AE} uses camera auto-exposure. \textbf{Random} selects a manual configuration uniformly and its reported performance averages outcomes over the available options.

\vspace{1ex}\noindent\textbf{Ground-truth-assisted references.}
\textbf{Oracle-S} selects a capture using ground-truth per-sample utility. For DET/SEG, selection uses per-image AP and reporting uses aggregate AP; Oracle-S is therefore a ground-truth-assisted reference rather than a guaranteed aggregate optimum.
\textbf{Oracle-F} selects one fixed configuration post hoc from average performance across models and scenes.
\textbf{Clean} evaluates the unshifted source images.
For shared-camera workloads, \textbf{Oracle$_{\rm Multi}$} selects one capture maximizing normalized mean task utility, with normalization defined in the workload experiment. These are diagnostic references, not operational policies. Per-sample scoring and oracle tie handling appear in Appendix~D.1.

\vspace{1ex}\noindent\textbf{Selector rationale.}
\label{subsec:selector}
We compare two complementary information sources: the target model's prediction scores and image statistics computed without model access. Both produce a label-free score per capture without retraining the target model. Their contrast examines whether model-derived confidence improves capture selection over an inexpensive model-independent signal, and at what computation cost.

\vspace{1ex}\noindent\textbf{Model-derived confidence (AS$_{\rm task}$).}
Following Lens~\cite{baekadaptive}, CLS uses maximum class probability. For structured outputs, we summarize native prediction scores: mean retained-instance confidence for DET/SEG, maximum candidate grounding score for REC, and mean foreground probability within the predicted mask for RES. CAP uses negative mean next-token entropy, measuring decoding certainty rather than visual correctness. Empty instance or foreground sets receive zero. These summaries provide a common model-aware reference across heterogeneous outputs without fitting a separate quality estimator. Their alignment with task utility is evaluated rather than assumed.

\vspace{1ex}\noindent\textbf{Image-derived entropy (AS$_{\rm img}$).} %
As a model-independent contrast, we use entropy of the grayscale intensity histogram. It measures intensity diversity through a 256-bin histogram, requiring one pass over the image and no learned model or spatial filtering. This permits candidate scoring before target-model inference. Appendix~C.5 compares its reliability and operation counts with six edge- and variance-based alternatives. Histogram entropy does not encode spatial arrangement or task semantics; its usefulness for capture selection must therefore be measured rather than inferred from its definition.

Both selectors apply Eq.~(\ref{eq:criteria}) to the acquired candidates. AS$_{\rm task}$ requires target-model evaluation of candidates, whereas AS$_{\rm img}$ needs no model outputs for ranking; downstream prediction is still required for the selected capture. Captioning additionally requires generation and, for the beam-decoded models, re-scoring. Appendix~C provides the precise scores, thresholds, and model-specific extraction procedures.

\subsection{Performance, Reliability, and Cost}

\textbf{Task utility.}
We report top-1 accuracy for CLS, COCO box/mask AP for DET/SEG, Acc@0.5 for REC, mIoU for RES, and CIDEr/SPICE for CAP. Scores are computed per environment and averaged within each split. CIDEr gaps are additionally expressed relative to the corresponding model's Oracle-S. Public checkpoints, preprocessing, and decoding settings remain fixed; implementation details appear in Appendix~D.1.

\vspace{1ex}\noindent\textbf{Signal reliability.}
AUROC, AUPR, and AURC assess how well a score separates predictions satisfying task-specific success criteria from those that do not. This global discrimination differs from ranking alternative captures of the same scene. We therefore report reliability separately from downstream performance after selection. Success labels and filtering conventions are specified in Appendix~C.6; lower AURC and higher AUROC/AUPR are better.

\vspace{1ex}\noindent\textbf{Offline versus live measurements.} Controlled-grid comparisons reuse cached predictions, ensuring that selectors operate on the same model outputs. Capture counts and exposure-time budgets characterize candidate acquisition, but do not establish wall-clock deployment latency. Live experiments instead use the request-to-RGB acquisition measurements, inference execution, and separate camera/Jetson power measurements described in §3.2. This distinction separates the utility available among alternative observations from the measured cost of obtaining and selecting them.

\section{Experiments}
\label{sec:experiments}
\vspace{2pt}

\begin{figure*}[!t]
  \captionsetup[subfigure]{aboveskip=2pt,belowskip=0pt}
  \centering
  \includegraphics[width=\linewidth]{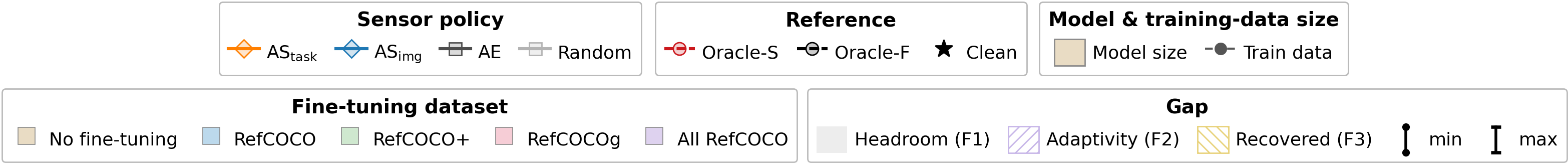}\\[-4pt]
  \begin{subfigure}[t]{0.4863\textwidth}
    \centering\vspace{0pt}%
    \includegraphics[width=\linewidth]{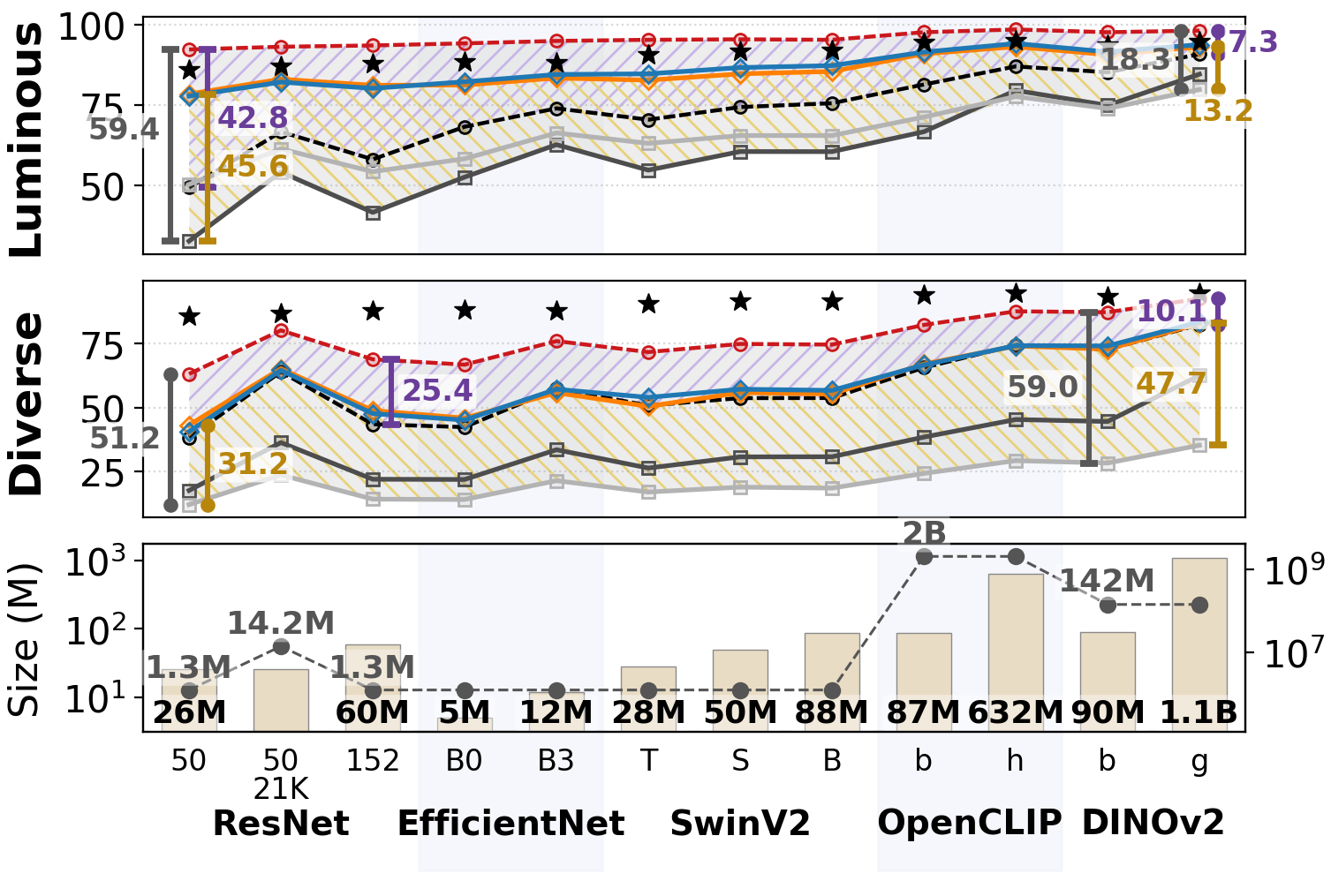}
    \caption{CLS (top-1 accuracy, \%).}\label{fig:res_cls}
  \end{subfigure}%
  \begin{subfigure}[t]{0.5137\textwidth}
    \centering\vspace{0pt}%
    \includegraphics[width=\linewidth]{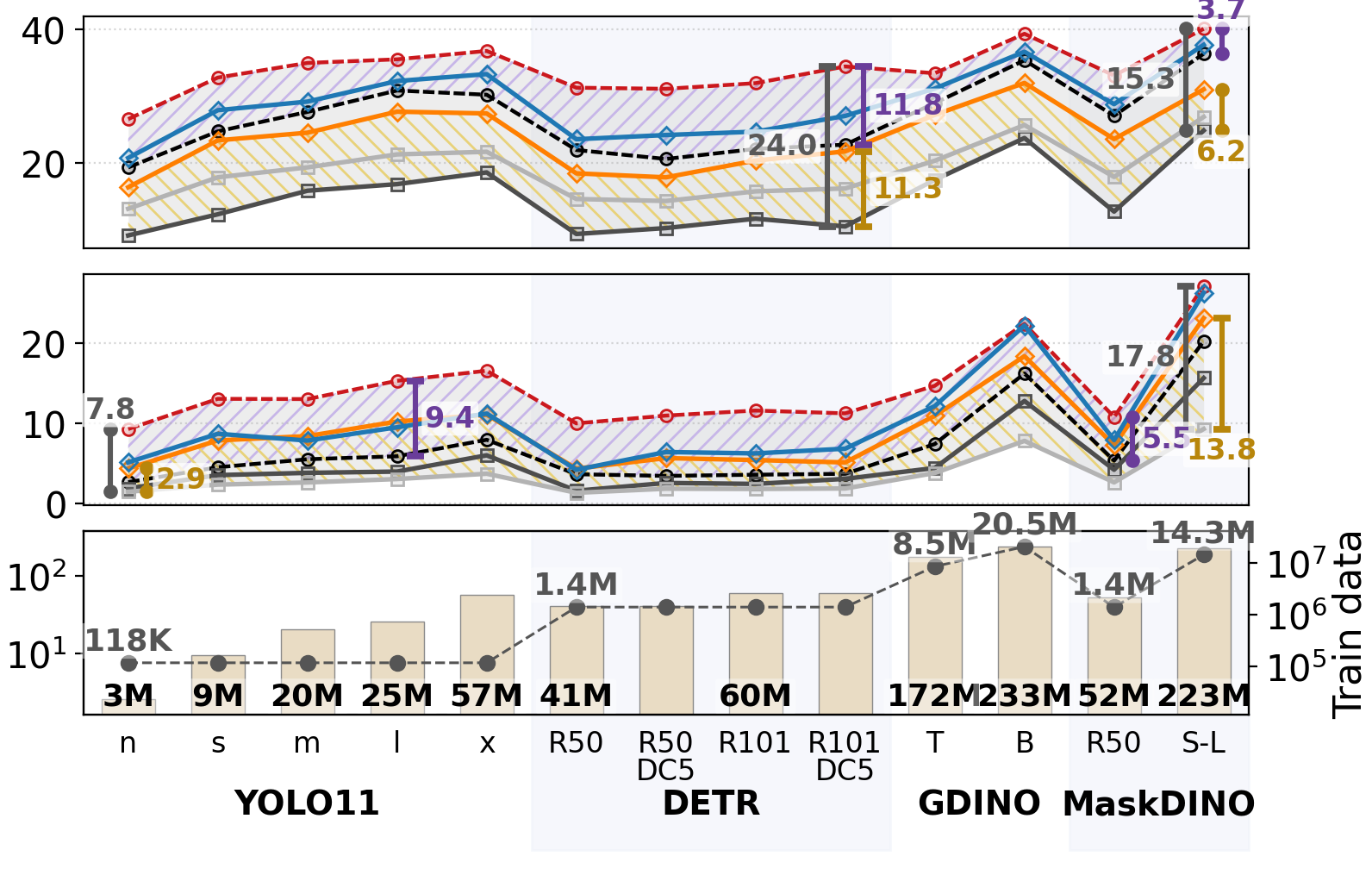}
    \vspace{-4ex}
    \caption{DET (box AP).}\label{fig:res_det}
  \end{subfigure}
  \par\vspace{6pt}
  \begin{subfigure}[t]{0.5177\textwidth}
    \centering\vspace{0pt}%
    \includegraphics[width=\linewidth]{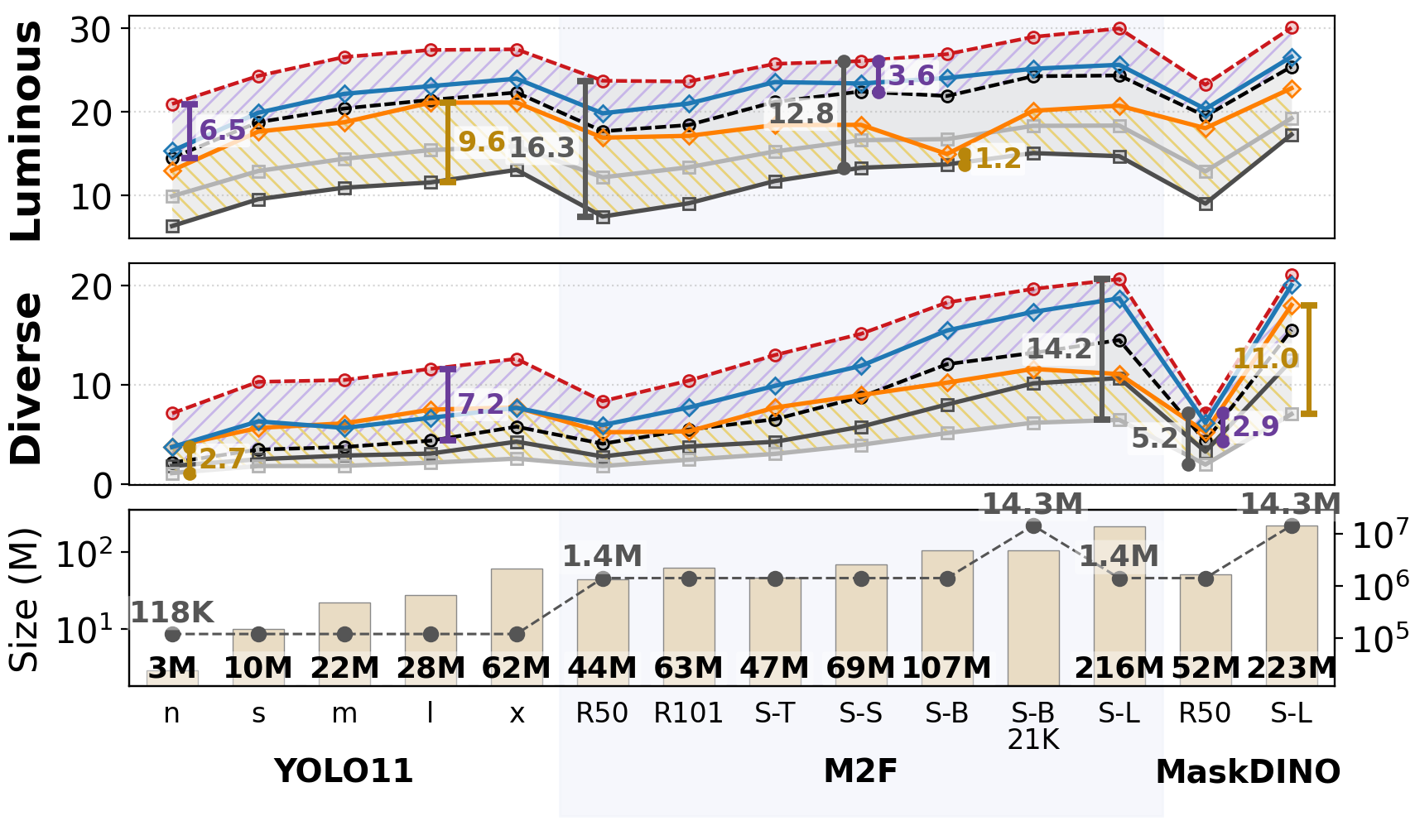}
    \vspace{-4ex}
    \caption{SEG (mask AP).}\label{fig:res_seg}
  \end{subfigure}%
  \begin{subfigure}[t]{0.4823\textwidth}
    \centering\vspace{0pt}%
    \includegraphics[width=\linewidth]{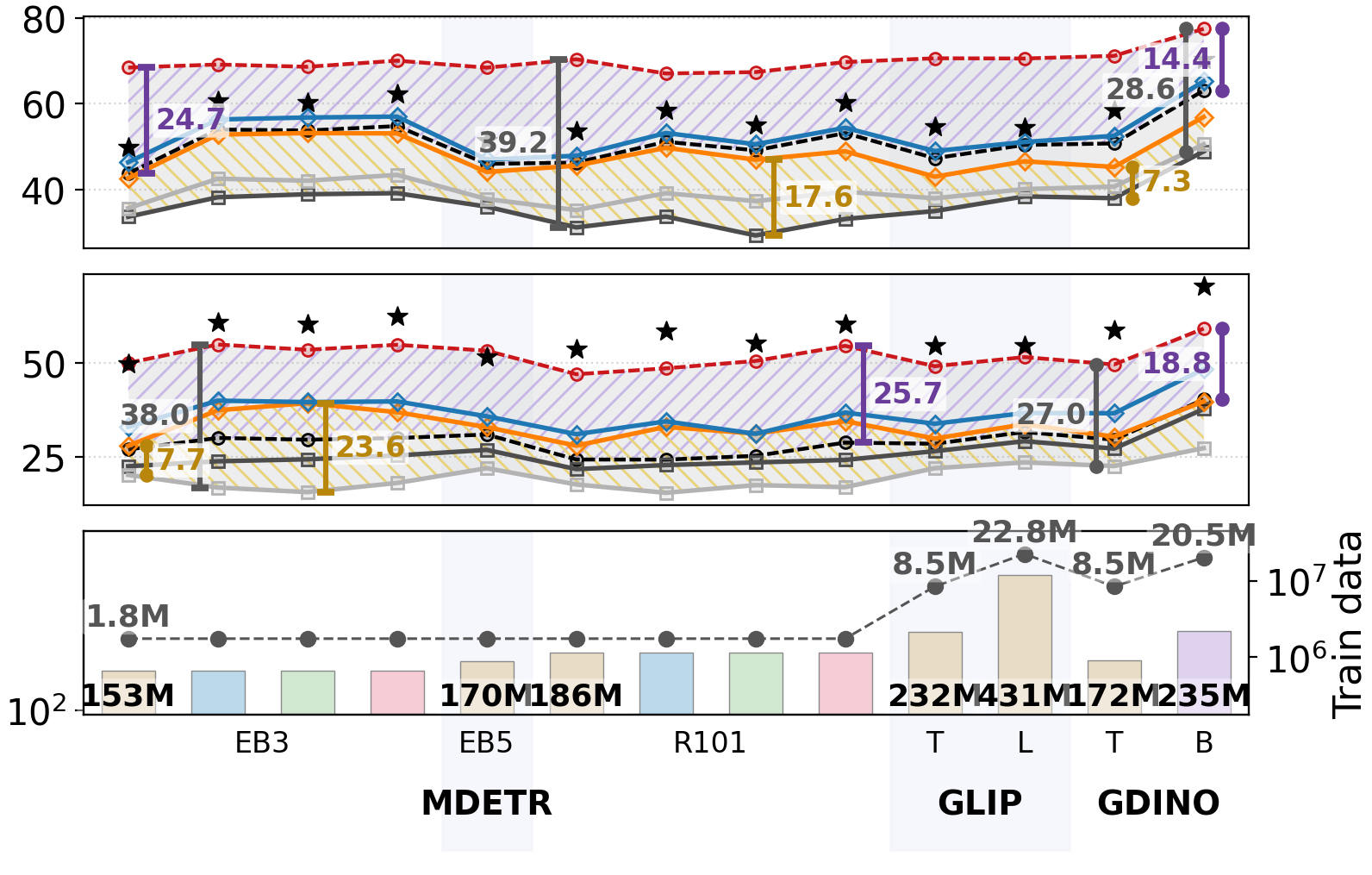}
    \vspace{-4ex}
    \caption{REC (Acc@0.5).}\label{fig:res_rec}
  \end{subfigure}
  \par\vspace{2pt}
  \begin{subfigure}[t]{0.2461\textwidth}
    \centering\vspace{0pt}%
    \includegraphics[width=\linewidth]{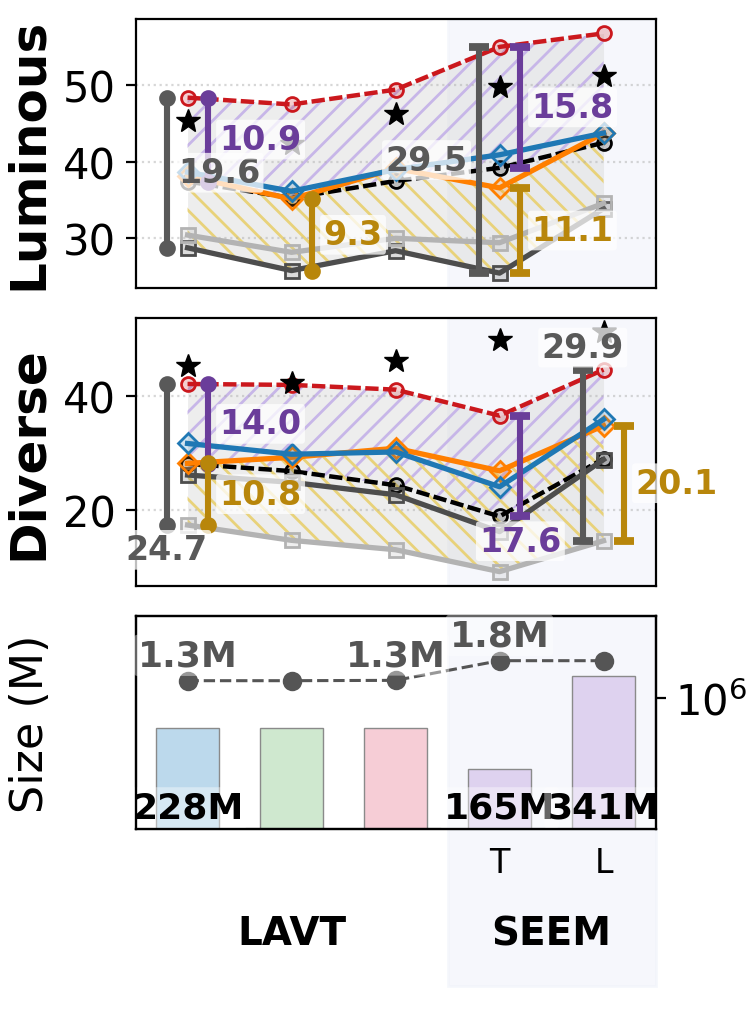}
    \vspace{-4ex}
    \caption{RES (mIoU).}\label{fig:res_res}
  \end{subfigure}%
  \begin{subfigure}[t]{0.3696\textwidth}
    \centering\vspace{0pt}%
    \includegraphics[width=\linewidth]{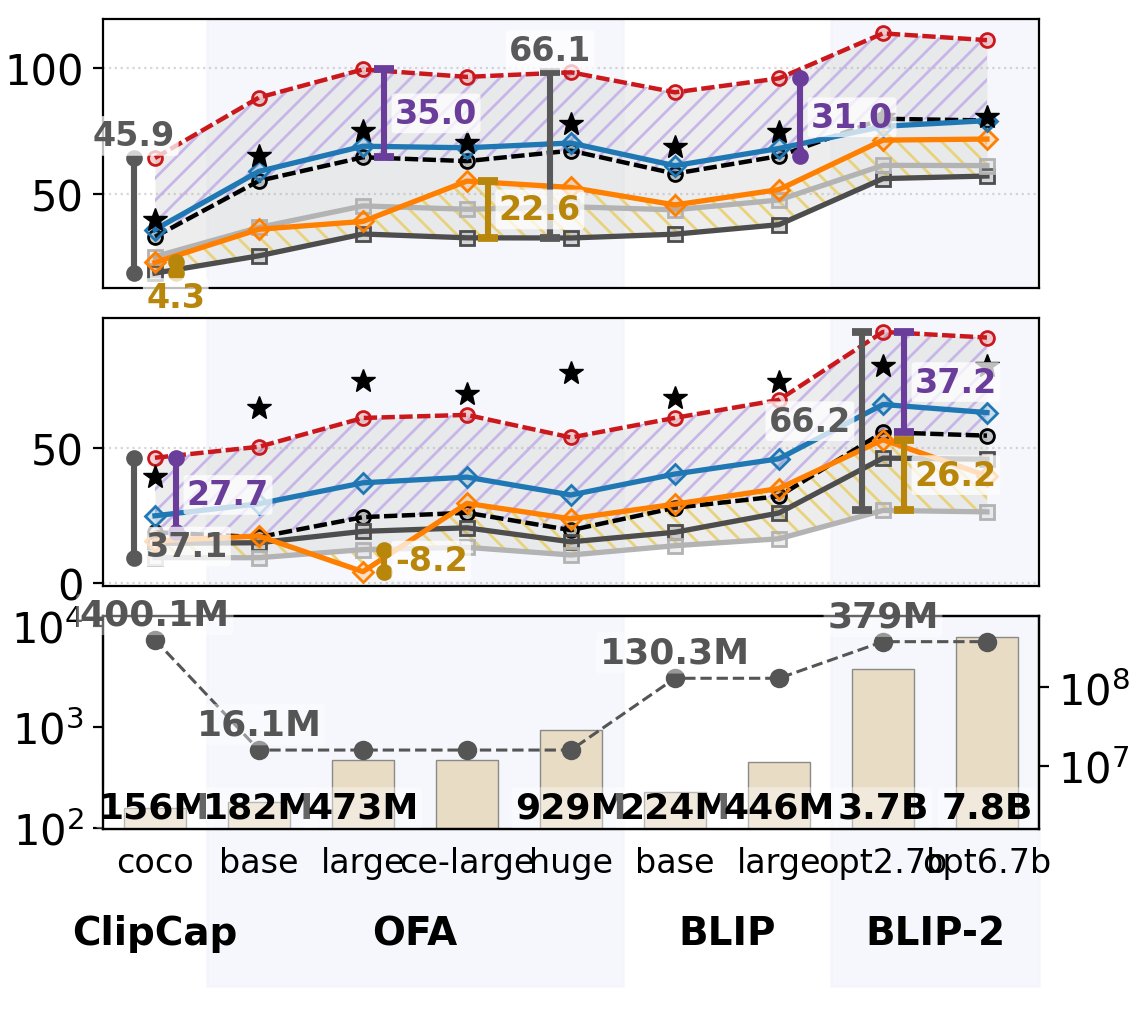}
    \vspace{-4ex}
    \caption{CAP (CIDEr).}\label{fig:res_cider}
  \end{subfigure}%
  \begin{subfigure}[t]{0.3843\textwidth}
    \centering\vspace{0pt}%
    \includegraphics[width=\linewidth]{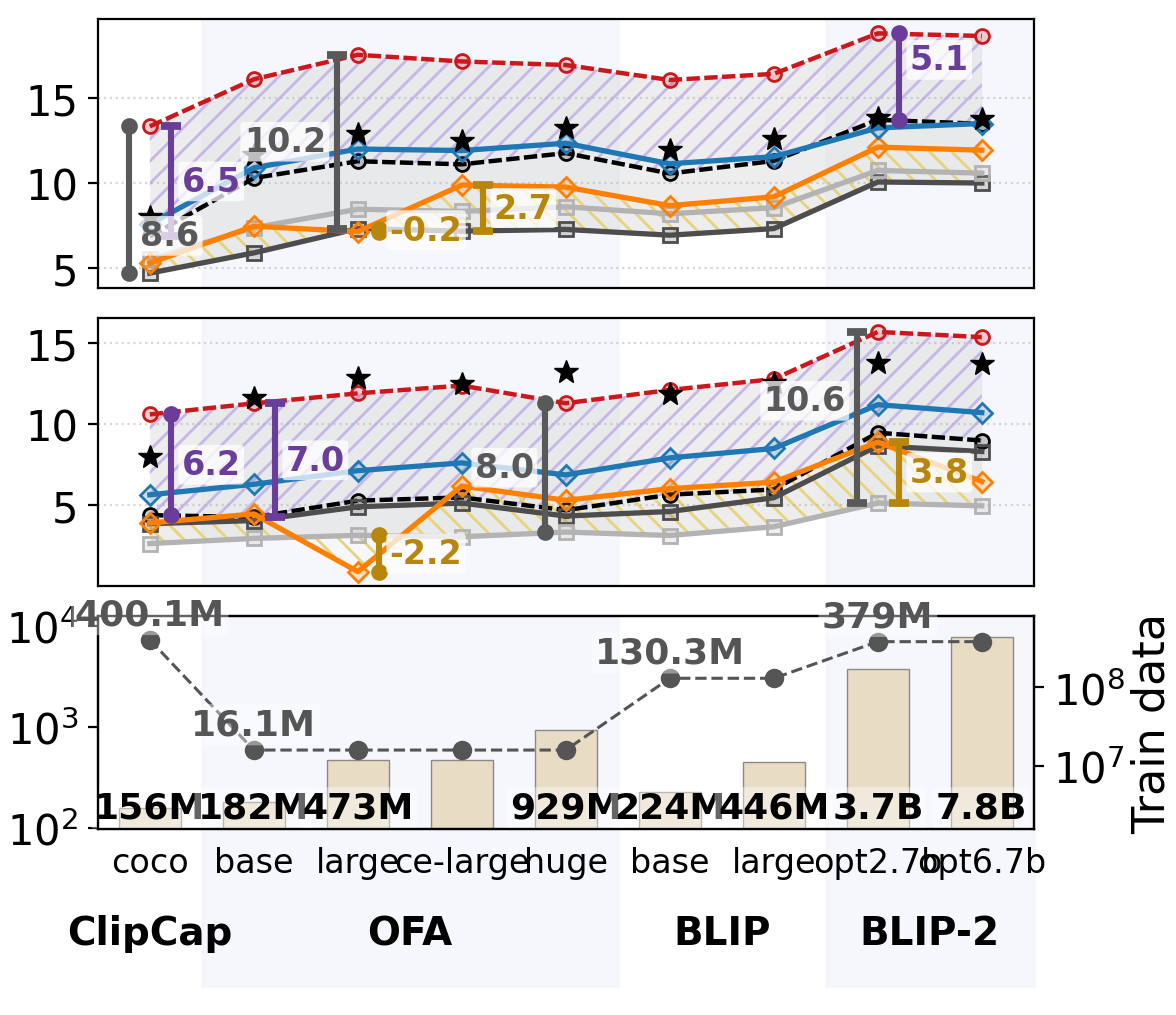}
    \vspace{-4ex}
    \caption{CAP (SPICE).}\label{fig:res_spice}
  \end{subfigure}
  \vspace{-2ex}
  \caption{
  Sensing utility across tasks and models on \benchmark. Controls, label-free selectors, and ground-truth-assisted references use the same task-specific test scenes. Results are averaged across acquisition environments; DET/SEG omit Clean for readability. Model and training-data sizes describe the evaluated checkpoints, not matched-cost comparisons.
  }
  \label{fig:generalizability}
\end{figure*}

\vspace{4pt}
Our experiments put \playground\ to work: \benchmark~(\S\ref{sec:benchmark}) provides the shared-scene playground, and the adaptive sensing baselines of \S\ref{sec:preliminary} provide the sensor-control strategies---66 models evaluated across six tasks (classification plus the five tasks \benchmark\ adds). Model utility is now measured over boxes, masks, referred objects, and captions rather than a single class label, raising two questions: \textit{(i)} whether adaptive sensing and its findings on classification extend to richer perception tasks, and which label-free proxies should drive it on each task; and \textit{(ii)} whether it can be deployed under limited capture budgets, runtime cost, and multi-task workloads. We study generalizability and proxy suitability~(\S\ref{subsec:generalizability}), real-time adaptation~(\S\ref{subsec:realtime}), and multi-task scenarios~(\S\ref{subsec:multitask}), closing with a qualitative analysis of what works, what fails, and what comes next~(\S\ref{subsec:quals}).

\vspace{1ex}\noindent\textbf{Datasets, models, and metrics.}
We evaluate across all six tasks---CLS and the five richer perception tasks \benchmark\ adds (DET, SEG, REC, RES, CAP)---on the test splits of both \benchmark\ subsets, Luminous and Diverse~(\S\ref{sec:benchmark}), following the evaluation protocols of \S\ref{sec:preliminary}. Additional evaluation of the five downstream tasks on Real-ES Meta, using four manual sensing grids (3a, 3d), is reported in the supplementary material. We summarize its main findings at the end of \S\ref{subsec:generalizability}.
The models span lightweight architectures \cite{tan2019rethinking,yolo11_ultralytics,kamath2021mdetr,mokady2021clipcap},
representative architectures \cite{he2016deep,liu2022swin,carion2020end,cheng2022masked,li2022grounded,yang2022lavt,wang2022ofa,li2022blip},
and SOTA architectures \cite{cherti2023reproducible,oquab2023dinov2,li2023mask,liu2024grounding,zou2023segment,li2023blip}
: 13 models for DET, 14 for SEG, 13 for REC, 5 for RES, and 9 for CAP, alongside 12 CLS models following previous research~\cite{baekadaptive}.

\vspace{1ex}\noindent\textbf{Sensor policies and reference points.}
We use the controls, reference selectors, metrics, and scoring procedures
defined in \S\ref{sec:preliminary}. AE and Random are collectively termed
non-adaptive sensing (nAS). For ImageNet-ES Meta, scores are computed
per environment and averaged over two environments for Luminous and
six for Diverse. Unless stated otherwise, selection is performed over the full capture budget ($K{=}N{=}27$ on the test splits); restricted budgets $K \ll N$ are studied in \S\ref{subsec:realtime}.

\begin{figure*}[!t]
  \captionsetup{aboveskip=3pt,belowskip=1pt}
  \centering
  \begin{minipage}[t]{0.72\textwidth}
    \vspace{0pt}\centering
    \includegraphics[width=\linewidth]{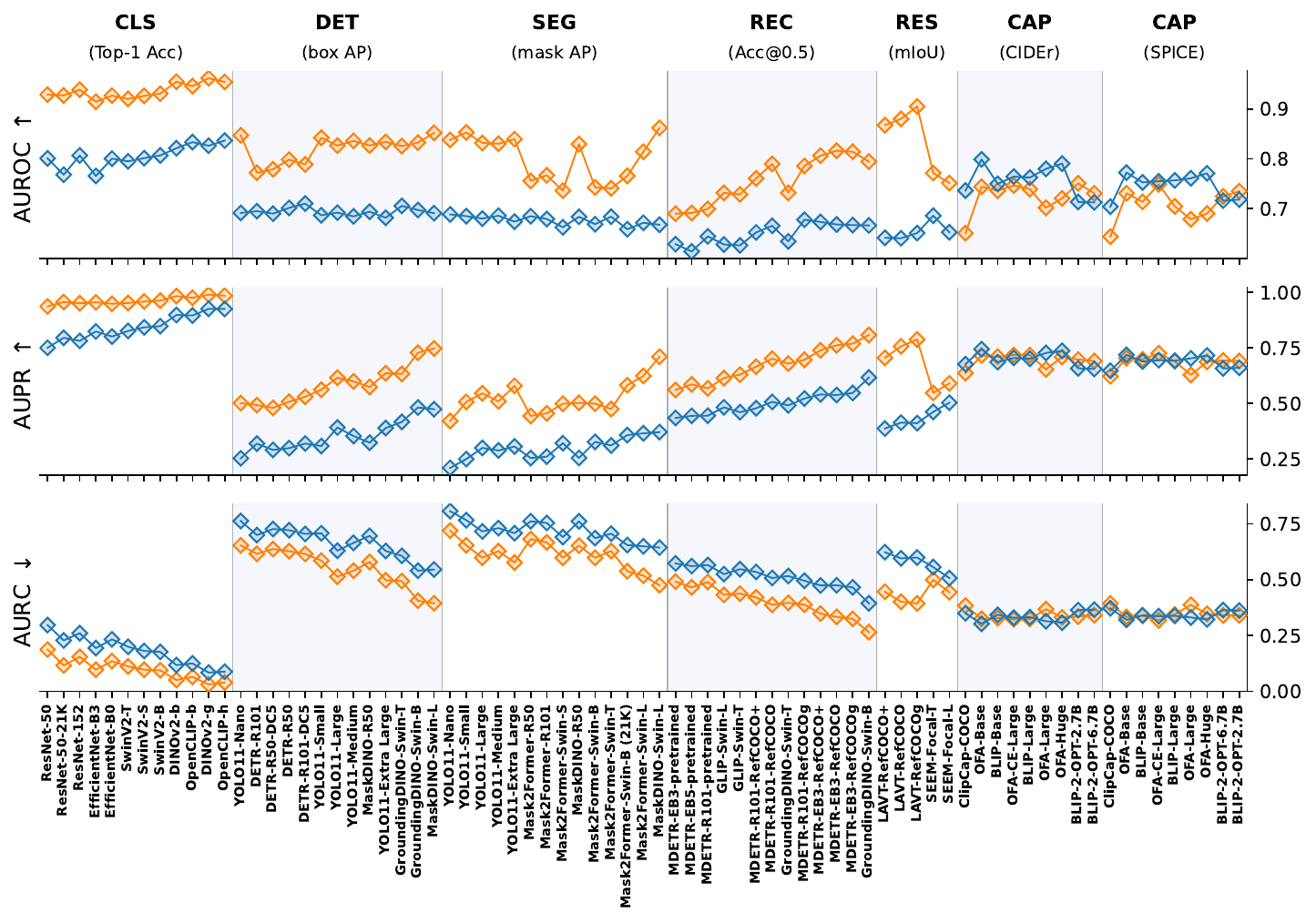}
    \caption{Proxy reliability (Luminous): AUROC/AUPR (higher is better) and
    AURC (lower is better) of confidence ($Q_{task}$) vs.\ pixel entropy
    ($Q_{\text{img}}$) across all 66 models, sorted by Clean performance within
    each task (per-model values in Tables~20 and~21; labels in Appendix~C.6).
    Confidence dominates from CLS through RES; on CAP the two proxies are
    close, with pixel entropy ahead for most models, mirroring
    Fig.~\ref{fig:generalizability}(f,\,g).}
    \label{fig:res_auroc}
  \end{minipage}\hfill
  \begin{minipage}[t]{0.26\textwidth}
    \vspace{0pt}\centering
    \includegraphics[width=\linewidth]{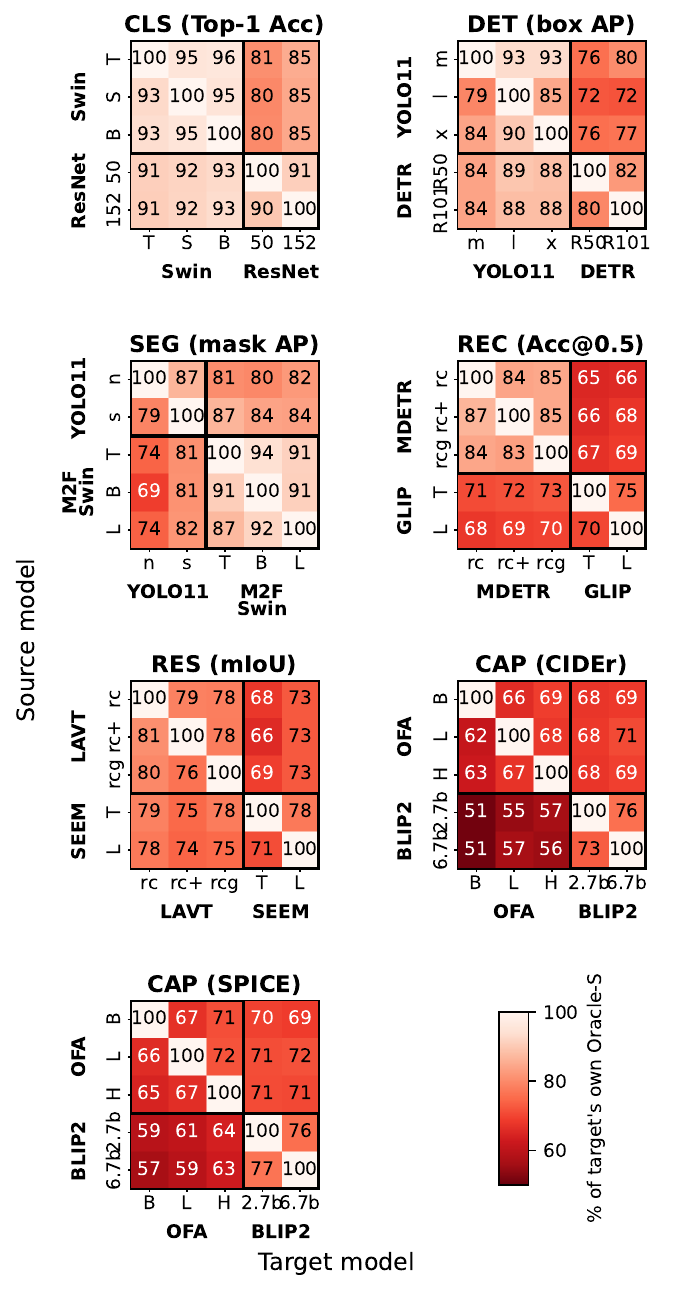}
    \caption{Oracle-S transfer between models (Luminous).
    Captures selected by the source model's Oracle-S are evaluated on
    the target model.}
    \label{fig:results_transfer}
  \end{minipage}
  \vspace{-2.5ex}
\end{figure*}

\subsection{Sensing Utility across Tasks and Models}
\label{subsec:generalizability}

On image classification, Lens~\cite{baekadaptive} established the promise of adaptive sensing, which we reproduce on \benchmark\ (Fig.~\ref{fig:res_cls}):
\textbf{(F1)} the oracle--nAS gap quantifies the promise of sensor control: per-scene oracle selection (Oracle-S) gains from 13.5\%p over the better nAS baseline to 59.4\%p over the worse---headroom recoverable by better sensing alone, without touching the model;
\textbf{(F2)} the gap between the two oracles dictates \emph{how} that headroom must be unlocked: per-scene, per-model selection (Oracle-S) beats even the best possible fixed setting (Oracle-F) by 7.3--42.8\%p---the \emph{adaptivity} gap annotated in
Fig.~\ref{fig:res_cls}---adaptation at every capture, not a better static configuration, is what pays;
\textbf{(F3)} Lens's task-specific (confidence-driven) selection---the classification instance of AS$_{\text{task}}$---recovers much of that headroom without any labels, gaining 8.5--28.0\%p over nAS and beating Oracle-F in most settings.
\textbf{(F4)} selected captures can match or exceed clean training-domain performance, i.e., sensor control acts as a generalization mechanism;
and \textbf{(F5)} the gains can substitute for up to a 50$\times$ model-size and 1{,}561$\times$ training-data difference (EfficientNet-B3 with AS$_{\text{task}}$ vs.\ OpenCLIP-h with AE)---encouraging for resource-constrained physical AI. These findings, however, are confined to classification; we examine, across the five downstream tasks, what survives, what changes, and what is new.

\vspace{1ex}\noindent\textbf{The fundamentals of adaptive sensing hold beyond classification.}
Figs.~\ref{fig:generalizability}(b)--(g) confirm this on all five new tasks: the nAS baselines trail every other line (barring rare exceptions, mostly on captioning), and the oracles sit far above them: Oracle-S surpasses both nAS baselines for \emph{every} model on \emph{every} task, split, and metric---by 13.1--18.3 AP on DET, while nAS attains only 28--55\% of Oracle-S CIDEr on CAP---and dominates Oracle-F throughout, extending (F1)--(F2). AS$_{\text{task}}$ alone recovers much of this headroom, gaining up to 7.5 AP (DET), 5.7 AP (SEG), 14.9 Acc@0.5 (REC), 10.6 mIoU (RES), and 17.0\% of Oracle-S CIDEr (CAP) over the nAS baselines (F3). Scaling cannot buy this back (F5): outside dense prediction on Diverse, even the \emph{weakest} model's Oracle-S exceeds the \emph{strongest} model's AE, and AS already realizes part of the gap---YOLO11-s (9.4M) with AS$_{\text{img}}$ surpasses GroundingDINO-B (233M, trained on 173$\times$ more data) on Luminous DET, and OFA-base (182M) overtakes the 42.9$\times$ larger BLIP-2-OPT-6.7B (7.8B) on Luminous CAP (58.9 vs.\ 57.0 CIDEr); further instances are noted in the figure captions.

\vspace{1ex}\noindent\textbf{The gains vary in size.}
What differs across tasks is not the kind of gain but its size: where the gain is large, sensor control clears not only Oracle-F but even the Clean reference (F4). On Luminous, Oracle-S matches or exceeds Clean for classification and REC (up to $+18.7$ Acc@0.5) and for every RES and CAP model, and AS$_{\text{task}}$ even beats Oracle-F outright on classification. For dense prediction the gain falls short on both counts: DET and SEG never reach Clean, and on Luminous, AS$_{\text{task}}$ generally trails Oracle-F across the downstream tasks. The two bars split on Diverse: AS$_{\text{task}}$ pulls ahead of Oracle-F again as fixed control loses ground, while the absolute damage grows and Clean stays out of reach nearly everywhere. In short, the gains are largest for grounding and generation and smallest for dense spatial tasks.

\vspace{1ex}\noindent\textbf{Which proxy wins where?}
Realizing these gains hinges on the proxy. In full-budget capture selection under the protocol of \S\ref{sec:preliminary}, AS$_{\text{img}}$ scores on average at least as high as AS$_{\text{task}}$ on every task, but the margin is uneven: negligible on classification and RES (at most $+1.1$ on average), clear on Luminous DET, SEG, and REC ($+3.9$ to $+5.1$), smaller on Diverse ($+1.0$ to $+3.2$), and decisive only on CAP ($+17.1$ to $+22.7\%$ of Oracle-S CIDEr), where AS$_{\text{task}}$ can even fall below the nAS lines.
Reliability is less equivocal: across all 66 models on the Luminous splits, Fig.~\ref{fig:res_auroc} shows AS$_{\text{task}}$ dominating AUROC, AUPR, and AURC from classification through RES, with CAP again the exception. Weighing both, AS$_{\text{task}}$ remains the proxy of choice from classification through RES---its average selection deficit never exceeds 5.1 points outside CAP, while its reliability edge is uniform---whereas CAP calls for image-level signals: token-level confidence rewards fluency rather than visual fidelity, so it misranks fluent but inaccurate captures.

\vspace{1ex}\noindent\textbf{Do oracle parameters transfer?}
They do not. Fig.~\ref{fig:results_transfer} applies the captures selected by one model's Oracle-S (rows) to another model (columns) under the protocol of \S\ref{sec:preliminary}, reporting performance as a fraction of the target's own oracle. Every off-diagonal transfer loses ground: recovery drops to 65--72\% at worst on the localization and grounding tasks (DET, SEG, REC, RES), and to 51--57\% on CAP under CIDEr and SPICE, with BLIP-2$\to$OFA transfers the weakest of all. It is markedly higher within the same model family (boxed blocks)---e.g., 87--94\% among Mask2Former variants versus 69--87\% across families on SEG---yet never complete. Optimal sensing is thus model-specific even within a task, reinforcing (F2)
and the model-targeted design of adaptive sensing.
Appendix~D.3 shows the landscape behind Oracle-S: no setting dominates, and recovering 95\% of it needs multiple settings.

\vspace{1ex}\noindent\textbf{Validation on Real-ES Meta.}
The supplementary evaluation on Real-ES Meta supports the oracle-based
findings (F1)--(F2): Oracle-S retains substantial headroom over nAS,
generally larger than on ImageNet-ES Meta depending on the sensing grid,
and continues to outperform Oracle-F. Recovering this headroom with
current selectors is less consistent (F3). Across the two types of sensing
grids, gains from AS$_{\mathrm{task}}$ over nAS are grid-dependent and
generally modest outside RES, leaving substantial oracle headroom
unrecovered. AS$_{\mathrm{img}}$ generally provides better
capture-selection performance on the other tasks. These results
motivate joint optimization of sensing-grid design, candidate
exploration, and proxies that go beyond model confidence to better
track downstream utility. Detailed results by task, model, and sensing grid are provided in Appendix~E.2.

\begin{figure}[tp]
  \centering
  \includegraphics[width=\linewidth]{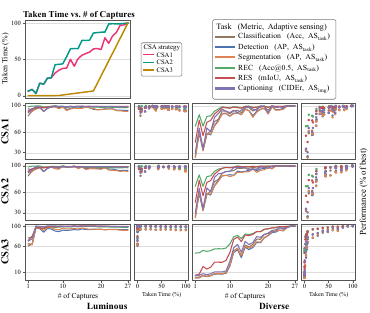}
  \captionsetup{font=small}
  \vspace{-5.5ex}
  \caption{Adaptive sensing under varying capture budgets on the Luminous and Diverse benchmarks (Offline). Per-task performance (rows: the three CSAs of Lens~\cite{baekadaptive}) is reported as \% of the full-budget best, plotted against the number of captures and the resulting taken time; the top-left panel relates taken time to the number of captures for each CSA. Colors denote tasks with their metrics and per-task proxies.}
  \vspace{-3ex}
  \label{fig:compare_csa}
\end{figure}

\begin{figure*}[t]
\centering
\includegraphics[width=\linewidth]{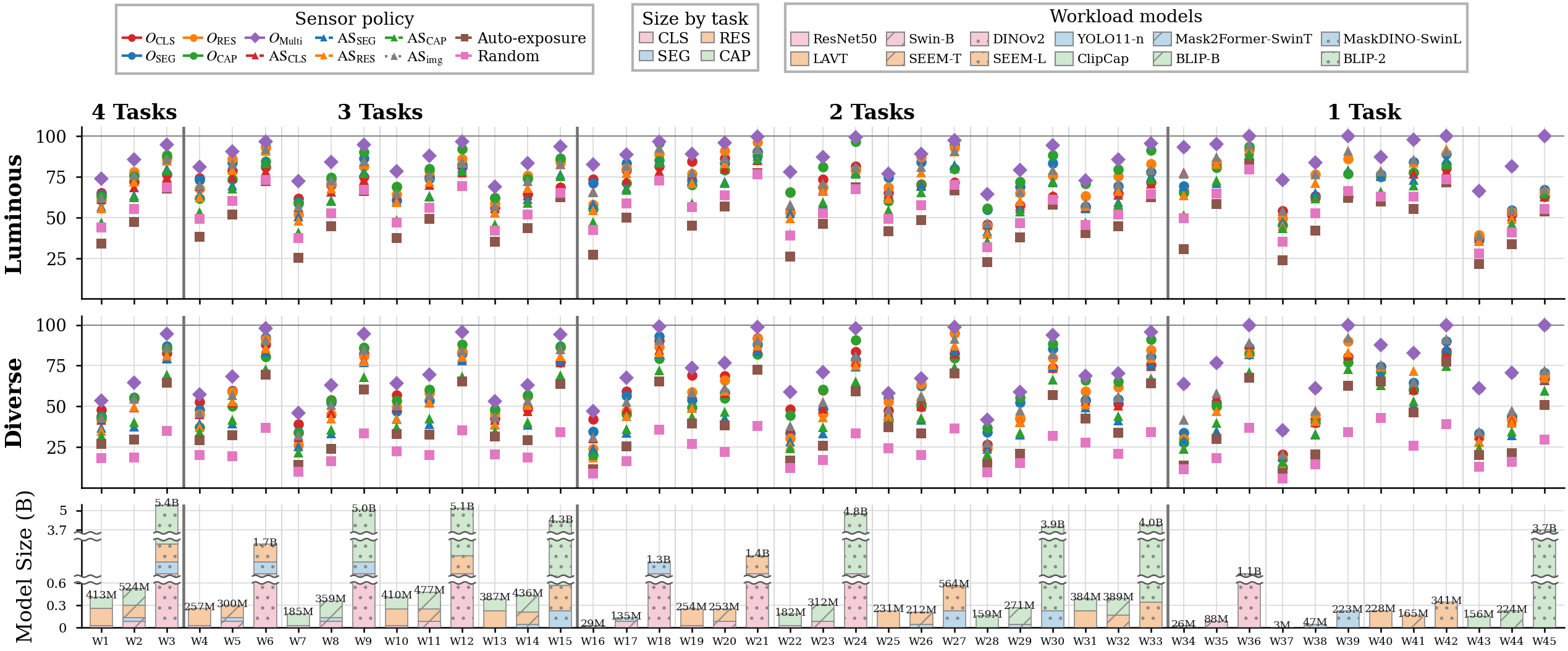}
\vspace{-5ex}
\caption{\textbf{Multi-task adaptive sensing, 45 workloads (W1--W45)}: 15 task
combinations of \{CLS, SEG, RES, CAP\} $\times$ 3 model tiers (efficient, standard,
SOTA), grouped by task count. Markers: each sensor policy's workload score
(\%)---per-task performance (CIDEr for CAP) over that task's own single-task Oracle-S at the SOTA tier,
averaged across the workload's tasks---on Luminous (top) and Diverse (middle);
Oracle$_{\text{Multi}}$ (purple diamond) is the upper bound. Bottom: total parameters,
stacked by task (colour) and tier (hatch), size axis compressed at wave marks.}
\label{fig:multi_task}
\vspace{-3ex}
\end{figure*}
\begin{figure*}[t]
\centering
\includegraphics[width=\linewidth]{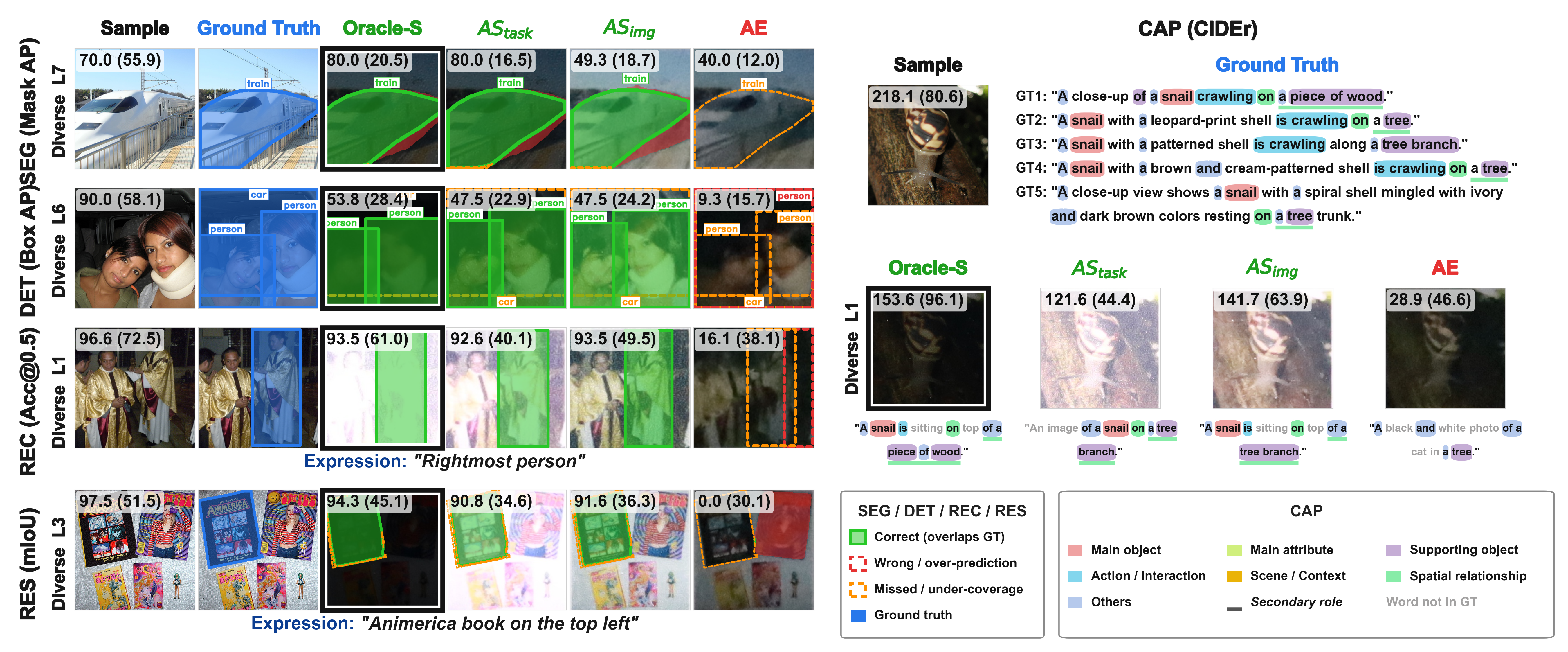}
\vspace{-6.5ex}
\caption{Image quality comparisons of capture-selection strategies across downstream perception tasks.
Samples are representative cases chosen by one rule: scenes in which the strategies' choices differ visibly, with the environment-level average printed next to each image-level score so that the example can be read against the mean.
In-image scores: image-level performance, with the environment-level average in parentheses. Word colors in captions denote dataset-defined semantic categories in ground-truth and predicted captions.}
\label{fig:s4dnn}
\vspace{-2ex}
\end{figure*}

\subsection{Analysis of Real-time Adaptation}
\label{subsec:realtime}

Whereas \S\ref{subsec:generalizability} uses the full capture budget ($K=N$),
deployment must balance perception quality against acquisition and processing
costs. We examine this trade-off through offline CSA comparisons on
ImageNet-ES Meta and online AE/Lens measurements on the Jetson testbed.

\vspace{1ex}\noindent\textbf{Offline analysis.}
Figure~\ref{fig:compare_csa} compares Lens's three candidate selection
algorithms (CSAs)~\cite{baekadaptive}, using the per-task AS proxy selected
by reliability (Appendix~D.2). On Luminous, the CSAs can retain $95\%$
of full-budget performance with as few as three captures, reaching
$0.12\%$ of full-budget capture time (3\,ms) under cost-based selection.
Diverse requires 7--25 captures and $24.7$--$79.2\%$ of capture time to reach
the same performance level. Additional long-shutter options can mislead the
proxy on Luminous, while performance on Diverse
is largely monotonic in the capture budget.

\begin{figure}[t]
    \centering
    \includegraphics[width=\columnwidth]{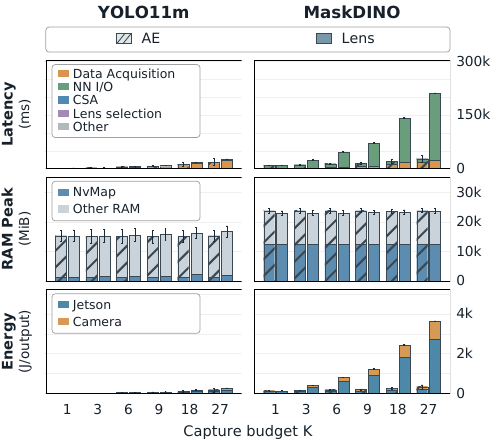}
    \caption{Live adaptation by model and capture budget, with shared
    y-scales across models.
    Resource bars show means and between-scene sample SD over five scenes,
    with one run per model, policy, and $K\in\{1,3,6,9,18,27\}$ (120 runs).
    Data Acquisition covers control, capture, and image processing;
    NN I/O covers input preprocessing, inference, and output processing.
    RAM Peak comprises NvMap and Other RAM at the same peak sample.
    Energy combines Jetson and camera costs; missing camera-power samples
    were interpolated.}
    \label{fig:rt_resources}
\end{figure}

\vspace{1ex}\noindent\textbf{Online analysis.}
Figure~\ref{fig:rt_resources} compares YOLO11m and MaskDINO on a Jetson AGX
Orin across five physical scenes with matched initial camera settings.
Lens evaluates $K$ candidate captures and returns the highest-scoring
prediction; AE adjusts exposure and gain at a fixed aperture and infers
only on the $K$th valid frame. With the lightweight YOLO11m, acquisition
dominates the cost of additional captures, accounting for 91\% of Lens's
latency at $K=27$. At this budget, Lens takes 26.2\,s and consumes
274.3\,J per output, versus 18.6\,s and 187.9\,J for AE
($1.4\times$ latency and $1.5\times$ energy). The gaps are much larger
with MaskDINO: 211.0\,s versus 27.4\,s ($7.7\times$), and
3,634.1\,J versus 337.8\,J ($10.8\times$), with NN I/O accounting for
89\% of Lens's latency. Peak system RAM is comparatively similar between
policies at $K=27$: 16.4 versus 15.1\,GiB for YOLO11m, and 23.1 versus
23.3\,GiB for MaskDINO. AE also incurs increasing acquisition latency and
energy as it observes more frames while adjusting exposure and gain.
Lens additionally evaluates every candidate, making the latency and energy
penalty of additional captures substantially larger for MaskDINO.

\subsection{Adaptive Sensing for Multi-task Scenarios}
\label{subsec:multitask}

Physical AI systems rarely run one model at a time, and because \benchmark\ co-annotates
a large share of its scenes across tasks~(\S\ref{sec:benchmark}), it raises a question
single-task evaluation cannot: how should a sensor capture \emph{one} image that serves
several tasks? Workloads combine four tasks spanning recognition, dense prediction,
grounding, and generation (CLS, SEG, RES, CAP)---all 15 combinations, each at three tiers
pairing every task's efficient, standard, and SOTA model, for 45 workloads (W1--W45) in
total. A workload's score averages, over its tasks, performance normalized by that task's
own single-task Oracle-S at the SOTA tier, and \textbf{Oracle$_{\text{Multi}}$} selects
the per-scene capture maximizing this joint score---the multi-task upper bound.

In Fig.~\ref{fig:multi_task}, no per-task oracle or AS baseline reaches
Oracle$_{\text{Multi}}$ on any multi-task workload, leaving 1--12 points of headroom
across splits.
Single-task criteria trade tasks against one another: even Oracle-SEG, which recovers the most on average, still trails Oracle$_{\text{Multi}}$ by up to 27 points. AS$_{\text{img}}$,
using no task signal, stays competitive throughout, and the nAS baselines remain far
below every oracle---the fundamentals (F1)--(F2) persist.

The scaling substitution (F5) carries over on Luminous: for every task combination, the
efficient tier under Oracle$_{\text{Multi}}$ outscores the SOTA tier under AE despite
1.5--77$\times$ fewer parameters (13$\times$ for the four-task workload)---so closing
this gap would let deployments trade model size for sensor control.
Multi-task adaptive sensing is thus an open problem that \benchmark\ makes measurable.

\subsection{Qualitative Analysis: What Works, What Fails, and What Comes Next}
\label{subsec:quals}

Fig.~\ref{fig:s4dnn} gives a qualitative view of the generalizability experiments (\S\ref{subsec:generalizability}) on ImageNet-ES Meta. It shows the capture that every selector actually picks on the Diverse test split (Luminous examples in Fig.~16). Each panel visualizes how closely that prediction matches the ground truth (GT); see the caption for details.
What works: Oracle-S selects captures that look wrong to humans---underexposed or washed out---yet whose predictions sit close to the ground truth, with per-scene scores at or near the ceiling (94.3 IoU on RES, 93.5 on REC, 153.6 CIDEr on CAP); on CAP it even beats the clean reference at the environment level (96.1 vs.\ 80.6 CIDEr). The AS baselines recover much of this per scene: AS$_{\text{task}}$ matches the scene's oracle outright on SEG (80.0), AS$_{\text{img}}$ on REC (93.5), and both come close elsewhere outside CAP---while choosing different images, AS$_{\text{img}}$ favoring captures that remain legible to humans and AS$_{\text{task}}$ often following the oracle into human-odd territory.
What fails: AE, tuned to human aesthetics, craters---0.0 IoU on RES and hallucinated content on CAP (``a cat'' on a snail scene)---and on CAP even AS$_{\text{task}}$ degrades to fluent but generic captions (121.6 vs.\ the scene's 153.6), the CAP inversion of \S\ref{subsec:generalizability} made visible.
What comes next: the best capture differs per scene, task, and model (F2)---dark for RES and CAP here, overexposed for REC---so sensor control should evolve toward model- and task-aware selection rather than human aesthetics; with capture sharing across models failing (Fig.~\ref{fig:results_transfer}) and multi-task workloads open (\S\ref{subsec:multitask}), model-agnostic quality signals and task-aware selection are the natural next steps. For additional qualitative results on ImageNet-ES, see Fig.~16.

\section{Conclusion}
\label{sec:conclusion}

We presented \playground, a multi-task benchmark and measurement suite for
environment--sensor shifts. Aligned spatial and language annotations enable
comparisons of alternative captures on the same scenes, with task-specific
human review and annotation audits supporting label quality.
Across 66 frozen models and six tasks on \benchmark, the controlled study
reveals headroom beyond a globally shared sensing configuration and
limitations of simple selection signals. Prediction reliability does not
consistently translate into capture-selection utility, selected captures
transfer imperfectly across models, and single-task selection can sacrifice
joint-workload performance.
\rbenchmark{} complements the controlled recapture core with directly
captured physical scenes (36 scenes and 15,950 captures) and acquisition
records, enabling sensing benefits to be examined alongside acquisition costs.
Future work should optimize sensing grids and candidate search, develop
task-utility proxies beyond model confidence, and pipeline acquisition with
inference to reduce end-to-end latency and energy.
Together, the annotations, metadata, protocols, and evaluation tools provide
a reproducible basis for investigating which sensing choices serve which
tasks and models, and at what cost.

\bibliographystyle{ACM-Reference-Format}
\bibliography{sec/references}

\end{document}